\documentclass[11pt,letterpaper]{article}
\usepackage[T1]{fontenc}
\usepackage[textwidth=6.4in,top=0.88in,bottom=0.95in]{geometry}
\usepackage{newtxtext}
\usepackage{amsmath,amsthm}
\usepackage{newtxmath}
\usepackage{inconsolata,microtype,graphicx,booktabs,array,xcolor,float}
\usepackage[round,authoryear]{natbib}
\usepackage[font=small,labelfont=bf,labelsep=period]{caption}
\AddToHook{env/table/begin}{}
\definecolor{linkblue}{HTML}{234D70}
\usepackage[hyperfootnotes=false,colorlinks=true,allcolors=linkblue,bookmarksnumbered=true]{hyperref}
\usepackage{bookmark}
\theoremstyle{definition}
\newtheorem{theorem}{Theorem}
\newtheorem{proposition}[theorem]{Proposition}
\newtheorem{corollary}[theorem]{Corollary}
\newtheorem{algorithm}{Algorithm}
\DeclareMathOperator{\TV}{TV}
\makeatletter
\g@addto@macro\UrlBreaks{\do\0\do\1\do\2\do\3\do\4\do\5\do\6\do\7\do\8\do\9}
\makeatother
\providecommand{\doi}[1]{\href{https://doi.org/#1}{\nolinkurl{doi:#1}}}
\renewenvironment{proof}[1][\proofname]{\par\pushQED{\qed}\normalfont
\noindent{\bfseries\upshape #1.}\enspace\ignorespaces}{\popQED\par}

\DeclareMathOperator{\KL}{KL}
\newcommand{\papername}{Reachability and Distributional Distortion in Hierarchical Top-p Sampling}
\hypersetup{pdftitle={\papername},pdfauthor={Sixian Zeng}}
\title{\bfseries Reachability and Distributional Distortion\\in Hierarchical Top-$p$ Sampling}
\author{Sixian Zeng\\[2pt]
  {\normalsize Qiuzhen College, Tsinghua University}\\
  {\small\href{mailto:zengsx26@mails.tsinghua.edu.cn}{\nolinkurl{zengsx26@mails.tsinghua.edu.cn}}}}
\date{}
\makeatletter
\renewcommand{\@maketitle}{\begingroup\centering
{\LARGE \@title\par}\vspace{9pt}
{\large\begin{tabular}[t]{c}\@author\end{tabular}\par}
\endgroup}
\makeatother
\begin{document}
\maketitle
\begingroup
\renewcommand{\thefootnote}{}
\footnotetext{This work has been submitted to the IEEE for possible publication. Copyright may be transferred without notice, after which this version may no longer be accessible.}
\endgroup
\begin{abstract}
How closely can a tree preserve a given distribution over answers when nucleus sampling is applied at every split? For $2/3<p<1$, every tree minimizing KL divergence from output to source retains all answers reachable under at least one tree. Once this set is fixed, the remaining distortion depends on how the survivors share the discarded probability mass. Every binary Huffman tree retains the entire set but assigns all discarded mass to a least probable survivor. Among trees with this support, it maximizes KL divergence and minimizes the probability of matching an independent source draw. A single edge contraction can reduce divergence without sacrificing reachability or single-draw agreement. At $p=.90$, it improves the sharp worst-case approximation factor from about $1.054$ to $1.027$. Proportional redistribution over all survivors yields the source conditioned on the reachable set and attains the KL lower bound. After sorting, one scan decides whether a binary tree can realize this distribution. For binary-encoded rational weights and any fixed rational $p$ in this range, allowing ternary splits makes the decision NP-complete even with three reachable answers. On 480 held-out JSON requests at $p=.90$, Huffman regrouping at fixed call probabilities made more correct calls reachable than either native field order, yet lowered single-draw accuracy by about $1.1$ percentage points in both comparisons.
\end{abstract}

\section{Introduction}\label{sec:intro}
A tool call can specify a resource before an action or an action before a resource. Both orders describe the same calls. A language model may assign them different probabilities because it sees different prefixes. Even if we hold the probabilities fixed, the order determines which calls compete at each step. Can the order alone put the correct call out of reach?

\begin{figure}[htb]
\centering
\includegraphics[width=.91\linewidth]{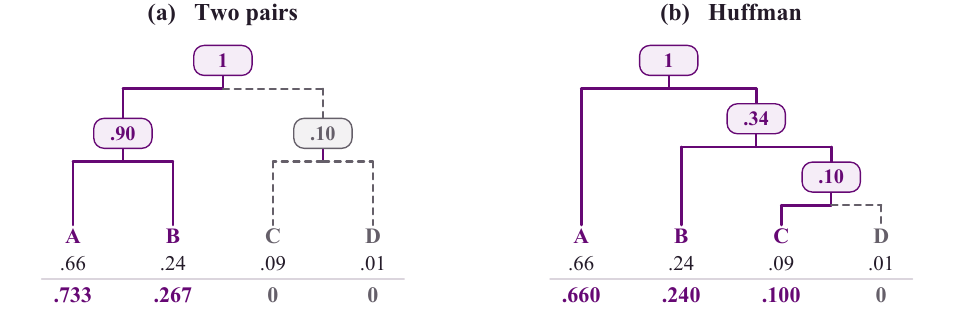}
\caption{Two groupings at $p=.90$. Nodes show original masses. Dashed edges are inaccessible. Below each letter are the original probability and, in bold, the draw probability rounded to three decimals.}
\label{fig:trees}
\end{figure}

Nucleus sampling keeps the heaviest branches until their combined share reaches $p$, then draws proportionally. In Figure~\ref{fig:trees} the pair AB reaches $.90$ exactly, excluding C and D. On the right both branches survive the first two splits. At the last split C takes all of $.10$.

\paragraph{What does recovering C change?}
The original mass lost falls from $.10$ to $.01$. Yet the chance of matching a second answer drawn independently from the original distribution falls too. On the left it is $(.66^2+.24^2)/.90=.548$. On the right it is $.66^2+.24^2+.10\cdot.09=.5022$. If we draw the target once and hold it fixed, the mean chance of at least one hit tends to $.90$ on the left and $.99$ on the right as the number of draws grows.

The example leaves a choice even after we decide to keep C. Should C receive all of D's probability? A tree can instead discard D at the root, sharing the gain among A, B and C in proportion to their original weights. This changes neither the surviving set nor its original mass. It does change the relative chances of drawing the three answers.

\paragraph{Which allocations can a tree realize?}
We fix a finite distribution and compare all trees with one leaf per answer. For $1/2<p<1$ the individually reachable answers form a prefix in decreasing probability order. For $2/3<p<1$ a binary Huffman tree keeps the whole prefix and assigns the lost mass to a least probable survivor. This allocation maximizes the divergence from output to source among trees with that support. Even so, losing any reachable answer costs strictly more. An optimal tree can always be chosen with at most three children per node.

One edge contraction spreads the gain over a larger group. We give sharp relative and additive guarantees for both constructions. Spreading the gain proportionally over the entire prefix would give the source conditioned on that prefix. For a binary tree a scan of the sorted weights tells us exactly when this is possible. A related test works for almost every source if we allow arbitrary branching. Exceptional sources can require partitioning the discarded leaves into groups of precisely prescribed mass.

\paragraph{What can be inferred about a correct draw?}
On the full prefix, the Huffman allocation minimizes the chance of matching an independent draw from the source. We determine exactly when the prefix size and the relative tail mass alone guarantee this minimum over all trees. We also exhibit reversals on next-token distributions. A benchmark label poses a different question. Recovering a correct answer may help little if it is rarely drawn.

A decoder restricted to one grammar may never have the full distribution needed for regrouping. We use Huffman as an offline reference. On a finite tool schema we can also score both field orders and replay either distribution on both token trees. This isolates the effect of grouping from the change in model scores.

Section~\ref{sec:support} identifies the reachable answers. Sections~\ref{sec:huff} and~\ref{sec:exact} ask how closely a tree can preserve their probabilities. Section~\ref{sec:utility} studies one and repeated draws. Section~\ref{sec:evidence} tests the comparisons on model scores and observed labels. Sections~\ref{sec:related} and~\ref{sec:conclusion} discuss prior results and implications. The \hyperref[guide:appendices]{appendix guide} locates the proofs and protocols.

\section{Which answers can a tree keep?}\label{sec:support}

Let $w$ be the distribution of a complete answer before truncation, with $\sum_i w_i=1$. Discard zero weights and index the remaining $d$ answers so that $w_1\ge\cdots\ge w_d>0$, breaking ties by a fixed label order. A tree $T$ has one leaf per answer. We allow all finite rooted trees with this leaf set, contract nodes with one child and allow arbitrary branching at every other internal node. A single answer is deterministic, so take $d\ge2$.

\paragraph{Local and global probability.}
Write $M(v)$ for the sum of the weights below a node $v$. When the sampler reaches $v$, it originally selects a child $c$ with probability $M(c)/M(v)$. These ratios telescope to $w_i$ on the path to leaf $i$. Thus regrouping the leaves preserves the original distribution.

At each internal node order the children by decreasing mass, using a deterministic tie rule. Local top-$p$ retains the shortest prefix with mass $K(v)\ge pM(v)$ and chooses among these children in proportion to their masses \citep{holtzman}. Equality stops the scan. We use the same threshold $1/2<p<1$ everywhere. At $p=1$ every tree returns $w$. Put $q_v=K(v)/M(v)$ and denote the resulting draw distribution by $F_T$. Its support $A_T=\{i:F_{T,i}>0\}$ consists of the leaves whose paths survive. For $i\in A_T$, write $\mathcal P_i$ for its internal ancestors. The change in the path probability is
\begin{equation}\label{eq:path}
 F_{T,i}=w_i\prod_{v\in\mathcal P_i}q_v^{-1}\ge w_i.
\end{equation}
Indeed, replacing $M(v)$ by $K(v)$ in the denominator multiplies the transition probability by $1/q_v$ \citep{gareev,kempton}. Every surviving answer gains probability or keeps its original weight.

Write $w(A)=\sum_{i\in A}w_i$. Total variation between distributions $F$ and $G$ is $\TV(F,G)=\frac12\sum_i|F_i-G_i|$. Because the two laws have the same total mass, this distance equals the sum of the deficits. By~\eqref{eq:path} all deficits occur at lost leaves, so
\begin{equation}\label{eq:tv}
 \TV(F_T,w)=1-w(A_T).
\end{equation}
Even if every split retains at least $p$, a tree of height $h$ can leave just $p^h$ of the original mass. In fact $w_i\ge p^h F_{T,i}$ on the support. To attain equality, give the continuing child on a longest path conditional probability $p$ at each of its $h$ edges and divide the rest positively among its siblings. Only this path survives. Its original weight is $p^h$.

\paragraph{A test on the remaining mass.}
A flat tree places all answers at the root and stops when their cumulative weight reaches $p$. To ask whether an answer can survive on at least one tree, we need a different sum. Define
\begin{equation}\label{eq:head}
 S_i=\sum_{j=i}^d w_j,\qquad S_{d+1}=0,\qquad k=\min\{i:w_i\ge pS_i\}.
\end{equation}
The last index qualifies since $S_d=w_d$. Call $[k]=\{1,\ldots,k\}$ the reachable prefix, or head, and its complement the tail. Write $a=w_k$, $D=S_{k+1}$ and $\kappa=p/(1-p)$. The stopping test gives $a\ge\kappa D$, so $D<a$ and no tie crosses the boundary. In Figure~\ref{fig:trees}, the first three suffixes weigh $1,.34,.10$. The test first succeeds at C.

\begin{proposition}[Individual reachability]\label{prop:head}
For $1/2<p<1$ and any deterministic tie rules,
\[
 \bigcup_T A_T=[k],\qquad \bigcap_T A_T=\{i:w_i>1-p\}.
\]
\end{proposition}
\begin{proof}
On a path to a tail leaf, take the first child whose descendants are all in the tail. Its parent contains a head leaf. Each child containing a head leaf has mass at least $a$ and precedes every child containing only tail leaves. Together the former children account for a fraction at least $a/(a+D)\ge p$ of the parent. The path is cut here or earlier.

For $i\le k$, start with leaf $i$ and attach each later leaf as a sibling of the growing block under a new binary root. The block is at least as heavy as the new sibling, and a tie keeps both. Now attach leaves $i-1,\ldots,1$ in this order. At step $j$ the new singleton has mass $w_j<pS_j$ and cannot displace the block. Thus $i$ survives.

Finally, a split removes at most $(1-p)M(v)\le1-p$ of the original mass. A heavier answer always survives. Isolating any answer of weight at most $1-p$ at the root lets its complement reach $p$ alone.
\end{proof}

\paragraph{Can one tree realize the union?}
A binary Huffman tree starts with the individual leaves and repeatedly joins the two lightest blocks, returning their sum to the queue \citep{huffman}. Write $H$ for its output law under local top-$p$. The tree can change with the input.

\begin{theorem}[Huffman allocation]\label{thm:huff}
For $2/3<p<1$, every Huffman tree keeps exactly $[k]$. For some $r\le k$ with $w_r=a$,
\begin{equation}\label{eq:huff}
 H_r=a+D,\qquad H_i=w_i\quad(i\le k,\ i\ne r).
\end{equation}
If $D>0$, the only split that discards mass and is reached with positive probability separates $r$ from the entire tail. In particular, the minimum total variation is $D$ and is attained exactly by trees keeping the whole head.
\end{theorem}

At a merge of $x\le y$, a split can discard $x$ only if $y\ge\kappa x>2x$. Yet every earlier merge used two inputs of mass at most $x$. Thus every other block must still be a single leaf. Appendix~\ref{app:queue} uses this observation to locate the cut and prove Theorem~\ref{thm:huff}. Tied minima can change the recipient $r$. At $p=2/3$, three equal leaves are individually reachable but every binary tree drops the singleton at its root. The other child reaches $2/3$ exactly.

\section{What does it cost to keep every reachable answer?}\label{sec:huff}

Fix $2/3<p<1$ for the rest of the analysis. All trees that keep the head lose the same mass. They differ in who receives it. Measure the distortion in nats by the Kullback--Leibler divergence from the output to the original law,
\begin{equation}\label{eq:cost}
 J(T)=\KL(F_T\Vert w)=\sum_{i\in A_T}F_{T,i}\log(F_{T,i}/w_i).
\end{equation}
We use natural logarithms. The reverse divergence is infinite as soon as one leaf disappears. Write $J_H=\KL(H\Vert w)$ and $J_*=\min_T J(T)$. The minimum includes all degrees. It exists since a tree without unary vertices has at most $d-1$ internal vertices and there are only finitely many such trees on the given labels.

\paragraph{Two ways to read the cost.}
Let $P_T(v)$ be the probability of reaching $v$ after truncation. Call a split a cut if $P_T(v)>0$ and $q_v<1$. Taking logs in~\eqref{eq:path} and summing over survivors gives
\begin{equation}\label{eq:local}
 J(T)=\sum_{v\ \mathrm{internal}}P_T(v)\log(1/q_v).
\end{equation}
Indeed the output masses of all leaves below $v$ sum to $P_T(v)$. Thus the same local loss costs more at a split visited more often.

Alternatively, let $A=A_T$ and write $w(i\mid A)=w_i/w(A)$ for $i\in A$, zero elsewhere. Substitution in~\eqref{eq:cost} gives
\begin{equation}\label{eq:cond}
 J(T)=-\log w(A)+\KL(F_T\Vert w(\cdot\mid A)).
\end{equation}
The first term pays for the missing answers. The second pays for changing the relative weights of the survivors. It is nonnegative and vanishes only at the conditional law, by applying $-\log t\ge1-t$ to $t=w(i\mid A)/F_{T,i}$ and averaging. Since $A\subseteq[k]$, the smallest conceivable cost is $-\log(1-D)$. A tree attains it exactly when it returns $Q=w(\cdot\mid[k])$.

\subsection{Can losing an answer lower the cost?}\label{sec:separation}

In Figure~\ref{fig:trees} the two-pair tree costs $-\log(.90)$ and Huffman costs $.10\log(10/9)$. Could a tree gain enough from a more even allocation to justify losing C?

On the full head the gains are nonnegative and sum to $D$. Concentrating them on a least probable survivor costs the most. Even that survivor outweighs a nonempty tail by a factor of at least $\kappa$. Losing one more answer costs at least its original mass in addition to $D$. This makes it possible to separate the two classes of trees without knowing which allocations each class can realize.

\begin{theorem}[Strict separation]\label{thm:separation}
For $2/3<p<1$,
\begin{equation}\label{eq:separation}
 A_T=[k]\ \Longrightarrow\ J(T)\le J_H,\qquad
 A_T\subsetneq[k]\ \Longrightarrow\ J(T)>J_H.
\end{equation}
For $D>0$, equality in the first comparison holds exactly when a single leaf of weight $a$ receives all of $D$. In the second comparison,
\begin{equation}\label{eq:margin}
 J(T)/J_H>1/(-\log p)\qquad(D>0).
\end{equation}
The right side is the infimum for fixed $p$ over finite sources with $D>0$ and trees missing a head leaf.
\end{theorem}

Appendix~\ref{app:separation} proves the strict comparison and Appendix~\ref{app:relative} gives the limiting example. At $.90$, every tree missing a head leaf costs more than $9.49$ times as much as Huffman when $D>0$.

\begin{corollary}[Three children suffice]\label{cor:degree}
For $2/3<p<1$, every tree that keeps $[k]$ has the same output law as some tree of maximum outdegree at most three. In particular, some such tree attains $J_*$.
\end{corollary}

Theorem~\ref{thm:separation} forces every minimizer to keep the head. At a visited split we can group all rejected children together and set aside the lightest retained child. The other retained children can then be separated by binary splits without losing any of them. The key inequality in Appendix~\ref{app:degree} uses full head support.

\subsection{Moving a cut up one level}\label{sec:contract}

In the right tree of Figure~\ref{fig:trees}, remove the node CD and attach C and D directly to its parent. B and C now compete with D in a single split. They jointly keep $.33$ of $.34$, so both share the gain. The cost falls to $.34\log(.34/.33)$. The same edit works even when the sibling of the removed node is a large subtree.

\begin{theorem}[One edge contraction]\label{thm:contract}
For $2/3<p<1$, Huffman attains $J_*$ if and only if $k=1$ or $k=d$. Otherwise let $\mathcal B$ be the leaf set of the sibling of the node joining $r$ to the tail in Theorem~\ref{thm:huff}, and let $b=w(\mathcal B)$. Contract the edge from this node to its parent. The new law $F_{\rm c}$ keeps $[k]$, multiplies the original weights on $\mathcal B\cup\{r\}$ by $1+D/(a+b)$ and leaves all other head weights unchanged. Its cost is
\begin{equation}\label{eq:contract}
 J_2=\KL(F_{\rm c}\Vert w)=(a+b+D)\log(1+D/(a+b))<J_H.
\end{equation}
\end{theorem}
\begin{proof}
For $k=1$ every tree returns leaf 1. For $k=d$ Huffman returns $w$. Otherwise $0<D<a$ and $a+D<1$, so the parent exists. Its other child contains only head leaves, hence $b\ge a$. Both children survived at the parent, so $b<p(a+b+D)$. Since $a+b>\kappa D$, we also have $p(a+b+D)<a+b$. The new split therefore keeps exactly the blocks of mass $b$ and $a$, in either order if tied. All other visited splits keep every child. Equations~\eqref{eq:path} and~\eqref{eq:local} give the law and cost. For $D>0$ the cost of sharing $D$ proportionally over mass $x>0$ has derivative
$\frac{d}{dx}[(x+D)\log(1+D/x)]=\log(1+D/x)-D/x<0$.
Increasing $x$ from $a$ to $a+b$ gives strict improvement.
\end{proof}

Sorting and heap merges use $O(d\log d)$ comparisons and additions and $O(d)$ storage. Mark the merge that joins the entire tail to a head leaf. With parent pointers, contracting its incoming edge takes constant time. Different merge ties can change $b$. At $p=.75$ with weights proportional to $(4,3,3,1)$ the distinguished block weighs four units. The remaining block of weight three can join this block or the original four. The sibling then weighs three or seven units.

\subsection{How much can one edit guarantee?}\label{sec:sharp}

Write $J_1=J_H$ and set $J_2=J_1$ if $k=1$ or $k=d$. For $j=1,2$ define
\begin{equation}\label{eq:constants}
 C_j=(j\kappa+1)\log\bigl(1+1/(j\kappa)\bigr).
\end{equation}
When $1<k<d$, the mass sharing the gain is at least $ja\ge j\kappa D$ for method $j$. The decreasing cost in the proof of Theorem~\ref{thm:contract} gives
\begin{equation}\label{eq:chain}
 D<-\log(1-D)\le J_*\le J_j\le C_jD\qquad(1<k<d).
\end{equation}
At $k=1$ both methods are optimal even though the last inequality can fail for $j=2$. For example, $w=(p,1-p)$ gives $J_2=C_1D>C_2D$. When $k=d$, all three costs vanish.

\begin{theorem}[Sharp relative and additive bounds]\label{thm:factor}
Fix $2/3<p<1$ and any Huffman tie rule. Over positive probability vectors of arbitrary finite length, for $j=1,2$,
\begin{equation}\label{eq:sharp}
 \sup_{d,w:\,D>0} J_j/J_*=C_j,\qquad
 \max_{d,w}(J_j-J_*)=C_j-1-\log C_j.
\end{equation}
No finite input attains the relative supremum. Three leaves suffice to attain the first additive maximum and four suffice for the second.
\end{theorem}

At $p=.90$ the sharp factor falls from $C_1=-\log p/(1-p)\approx1.054$ to $C_2\approx1.027$. The two types of error are largest in different regimes. A growing number of equal head leaves can drive $D$ to zero while the ratio approaches $C_j$. The additive gap is bounded by $C_jD+\log(1-D)$ in~\eqref{eq:chain} and peaks at $D=1-1/C_j$. Appendices~\ref{app:relative} and~\ref{app:additive} construct sources where the proposed tree reaches its upper bound and another tree on the same leaves returns $Q$. This raises the question of when $Q$ is possible at all.

\section{Can local cuts reproduce conditioning?}\label{sec:exact}

Conditioning gives every head leaf the same multiplier $1/(1-D)$. A sampler that knows $w$ can draw from $Q$ directly. Here the probabilities at each split must still come from the original masses, including the tail. Can a tree realize $Q$ under that restriction? Equivalently, when does $J_*=-\log(1-D)$?

For $k=1$ or $k=d$, Huffman already returns $Q$. Throughout this section suppose $1<k<d$ and $2/3<p<1$. Consider first a tree realizing $Q$ with one cut. It must discard the entire tail at the root, since every head leaf must gain and every tail leaf must disappear. Below that cut, each retained group must stay intact. This suggests repeating the suffix test on the head alone.

\begin{theorem}[One cut and binary trees]\label{thm:onecut}
Some tree with exactly one cut realizes $Q$ if and only if
\begin{equation}\label{eq:onecut}
 w_i<\kappa\sum_{\ell=i+1}^k w_\ell\qquad(2\le i<k).
\end{equation}
When $d=k+1$ this test decides feasibility over all trees. A binary realization of $Q$ exists if and only if the inequalities hold for $1\le i<k$.
\end{theorem}

The difference is rank one. If all inequalities hold, we can discard the tail and keep the entire head intact with a binary Huffman subtree. If only rank one fails, the root can separate leaf 1, the remaining head and the tail in a single ternary split. The first two branches survive together. Conversely, in a binary realization each fork retaining both children must preserve their relative shares after the lost leaves are removed. Appendix~\ref{app:tests} proves necessity in both cases.

\begin{algorithm}[One scan after sorting]\label{alg:scan}
For sorted positive probabilities start with remaining mass $S=1$ and two minima $L_1=L_2=+\infty$. At rank $i$, subtract $w_i$ from $S$ and form $z=S-w_i/\kappa$. Stop at the first $z\le0$, setting $k=i$ and $D=S$. Otherwise update $L_1\gets\min(L_1,z)$ and, if $i\ge2$, $L_2\gets\min(L_2,z)$. In the interior, return $L_1>D$ for binary feasibility and $L_2>D$ for one cut.
\end{algorithm}

After subtraction $S=S_{i+1}$. Thus $z\le0$ is the original stopping test, and for earlier ranks $z>D$ is exactly the strict inequality on the head alone. Equality fails that inequality. An empty minimum remains infinite. The scan uses $O(d)$ arithmetic operations and constant auxiliary storage after sorting. These counts treat exact comparisons and arithmetic as unit operations. Constructing the trees also requires storing their nodes.

\paragraph{When can several cuts do more?}
At $p=.75$ take weights proportional to $(24,18,6,1,1)$. Rank 2 fails~\eqref{eq:onecut} at equality, $18=3\cdot6$. Yet a root with groups $(24,1)$ and $(18,6,1)$ works. Each group weighs 25 and keeps 24 units. In the second group 18 alone falls short of $.75\cdot25$. Both groups amplify their survivors by $25/24$, exactly the common multiplier required by $Q$.

\begin{corollary}[Almost every source]\label{cor:generic}
Fix $d$ and $2/3<p<1$. Except on a set of relative Lebesgue measure zero in the probability simplex, for sources with $1<k<d$, condition~\eqref{eq:onecut} decides whether any tree realizes $Q$.
\end{corollary}

If conditioning is feasible but one cut cannot suffice, disjoint groups must lose exactly the same positive fraction of their mass. Such an equality breaks under arbitrarily small transfers within one group, as proved in Appendix~\ref{app:generic}. The exceptional sources matter for exact computation. Rational inputs themselves form a null set.

\begin{theorem}[Exact conditioning]\label{thm:hard}
Fix a rational $p\in(2/3,1)$ and a polynomial-time tie rule. Given positive rational probabilities encoded in binary, deciding whether any tree realizes $Q$ is NP-complete, even with $k=3$ and at most three children per node.
\end{theorem}

In the reduction in Appendix~\ref{app:partition}, two groups have equal surviving mass. Equal amplification forces each to contain precisely half the tail. The number of tail leaves can grow even though only three answers are reachable. Theorem~\ref{thm:hard} concerns exact conditioning. It gives no approximation hardness for KL. Corollary~\ref{cor:degree} explains why allowing more than three children cannot change this decision.

\section{When does full coverage cost a match?}\label{sec:utility}

So far we have measured distortion. How much of the gain goes to answers likely to be correct? First draw a target $Y$ from $w$, independently of the decoder output $I\sim F$. Given $I=i$, its chance of matching $Y$ is $w_i$. Thus the one-draw agreement is
$A(F)=\Pr(I=Y)=\sum_i F_i w_i$. For a fixed benchmark answer $y$, the hit probability is instead $F_y$. These quantities can move in opposite directions.

\paragraph{Among trees with full coverage.}
For any nondecreasing function $u:[0,1]\to\mathbb R$, write $U_u(F)=\sum_i F_i u(w_i)$. Taking $u(x)=x$ gives $A(F)$. If $F_T$ retains the head, every head weight gains or stays unchanged by~\eqref{eq:path}. Huffman allocates the entire gain to a leaf with the lowest value of $u$ on the head. Hence for $2/3<p<1$,
\begin{equation}\label{eq:full}
 U_u(F_T)-U_u(H)=\sum_{i\le k}(F_{T,i}-w_i)\bigl(u(w_i)-u(a)\bigr)\ge0 .
\end{equation}
The same allocation that maximizes KL on this support minimizes agreement.

\paragraph{Does the contraction improve both quantities?}
For $1<k<d$, Theorem~\ref{thm:contract} gives each $i\in\mathcal B\cup\{r\}$ a gain of $Dw_i/(a+b)$. In~\eqref{eq:full} the term for $r$ vanishes because $w_r=a$. Thus
\begin{equation}\label{eq:bridge}
 A(F_{\rm c})-A(H)=\frac{D}{a+b}\sum_{i\in\mathcal B}w_i(w_i-a)\ge0 .
\end{equation}
KL falls strictly. Agreement rises strictly exactly when some leaf in $\mathcal B$ weighs more than $a$. The total $b$ alone cannot decide this. At $p=.75$ with $w=(.3,.3,.3,.1)$, the sibling contains two leaves of weight $.3$. Here $b=.6>a$ but agreement stays at $.3$.

\begin{table}[htb]
\centering
\caption{Four trees on the same answers as Figure~\ref{fig:trees}, at $p=.90$. Agreement uses an independent target from $w$. The last column fixes C as the correct answer. All three trees below the first row keep exactly A, B and C.}
\label{tab:example}
\small
\begin{tabular*}{.97\linewidth}{@{\extracolsep{\fill}}llrrr@{}}
\toprule
Tree & Leaves sharing the gain & KL (nats) & Agreement & Hit on C\\
\midrule
Two pairs & A, B & .105361 & .548000 & .000000\\
Huffman & C & .010536 & .502200 & .100000\\
One contraction & B, C & .010150 & .503291 & .092727\\
Conditioning & A, B, C & .010050 & .506364 & .090909\\
\bottomrule
\end{tabular*}
\end{table}

In Table~\ref{tab:example}, the contraction raises agreement because B outweighs C. Yet the hit probability on C falls from $.10$ to $.09\cdot .34/.33$. To realize $Q$, separate D at the root, then split A from BC and finally B from C. Both later splits retain both children. Now C receives $.09/.99$, even less. The direction of the label effect depends on which answer is correct.

\paragraph{What if a tree drops a reachable answer?}
A heavy branch can consist of many light leaves. A cut in its favor can then remove an answer with a higher match probability than most of the survivors. To control this possibility count each head leaf once and charge the entire tail in units of the smallest head weight. Define
\begin{equation}\label{eq:size}
 \tau=D/a,\qquad s=k+\tau,\qquad 0\le\tau\le1/\kappa .
\end{equation}
However many leaves it contains, the tail contributes less than one to $s$. In Figure~\ref{fig:trees}, $s=3+.01/.09=3+1/9$. Splitting leaf D into a thousand lighter leaves would leave this value unchanged.

Equation~\eqref{eq:bridge} needed no restriction on $s$. For a guarantee over all trees the threshold is $1/(1-p)$. Since $s\le d$, the test $s\le1/(1-p)$ holds whenever $p\ge1-1/d$. At $p=.90$ it covers every $k\le9$, regardless of the number of tail leaves, as well as $k=d=10$. The next theorem compares the original weights of sampled answers in increasing convex order \citep{orders}.

\begin{theorem}[One-draw agreement]\label{thm:order}
Let $2/3<p<1$. If $s\le 1/(1-p)$, then for every tree $T$ and every nondecreasing convex $u:[0,1]\to\mathbb R$,
\[
 U_u(H)\le U_u(F_T),\qquad A(H)\le A(F_T).
\]
Equality in agreement holds exactly when $F_{T,i}=w_i$ for every $i$ with $w_i>a$. Losing a head leaf strictly increases agreement except at $s=1/(1-p)$ with all head weights equal.

The condition is sharp as a guarantee based on $(p,k,\tau)$. For every feasible triple above this boundary, some distribution with that triple admits a binary tree with strictly lower agreement than Huffman.
\end{theorem}

\paragraph{The key comparison.}
Consider a cut that drops a head leaf. Let $L$ be the discarded mass at the split, $K$ the retained mass and $B$ all leaves below the retained children, before any later cuts. Then $K\ge\kappa L$ and $L\ge a$. Both samplers return answers of weight at least $a$, so replacing $u(x)$ by $u(\max\{x,a\})$ leaves the final comparison unchanged. For the average over $B$ we keep the original averaging probabilities $w_i/K$. The weighted harmonic mean of these adjusted weights is
\begin{equation}\label{eq:harmonic}
 \frac{K}{\sum_{i\in B} w_i/\max\{w_i,a\}}
 \ \ge\ \frac{K}{k-1+\tau}\ \ge\ L.
\end{equation}
Indeed, at most $k-1$ head leaves remain at this split and the sum of the tail terms is at most $\tau$. The last inequality uses $k-1+\tau\le\kappa$. Thus the adjusted arithmetic mean on the retained side is at least as large as every discarded weight. Convexity turns this into a comparison of utilities. Appendix~\ref{app:local} sums the local changes, handles equality and identifies which utilities can be used.

The rank chain isolates the heaviest remaining leaf at each split. Under Theorem~\ref{thm:order} it induces the same distribution of original weights as Huffman. It keeps the entire head except at the uniform-head endpoint (Appendix~\ref{app:rank}). Outside the stated range it can discard even the most probable answer.

\paragraph{A test for reversal.}
For $2/3<p<1$, suppose $w_1\le1-p$ and the head weights are not all equal. Isolate the most probable leaf at the root and build a Huffman tree on the rest. The root drops leaf~1. The suffix tests for the other leaves are unchanged by scaling. Consequently the new tree has the agreement of Huffman conditional on drawing an answer other than leaf~1, with $Y$ still drawn from $w$. Denoting its law by $G$, we have
\begin{equation}\label{eq:reversal}
 A(H)-A(G)=\frac{w_1}{1-w_1}\bigl(w_1-A(H)\bigr)>0.
\end{equation}
Huffman gives positive probability to at least one lighter head leaf, which gives strictness. Appendix~\ref{app:reverse} constructs such a distribution for every triple in the last part of Theorem~\ref{thm:order}.

\paragraph{Repeated draws.}
For a single target $Y$ and $m\ge1$ independent draws from $F$, the chance of at least one hit is
\begin{equation}\label{eq:hit}
 A_m(F)=\sum_i w_i\bigl[1-(1-F_i)^m\bigr].
\end{equation}
As $m$ grows, this converges to the original support mass. For $2/3<p<1$ let $B_T=w([k]\setminus A_T)>0$ be the mass of answers lost by a competitor. Each head answer receives probability at least $a$ under Huffman, so
\[
 A_m(H)-A_m(F_T)\ge B_T-(1-D)(1-a)^m.
\]
Indeed, the competitor can hit at most the mass $1-D-B_T$ of its support. Huffman misses a target in the head with conditional probability at most $(1-a)^m$. Thus Huffman eventually wins against any tree dropping a head leaf, even outside Theorem~\ref{thm:order}. In the strict regime the preference reverses, though the bound need not give the first winning budget. For a fixed label $y$, $1-(1-F_y)^m$ preserves the one-draw ordering. A reversal on benchmark labels requires averaging across items.

\section{How much does the grouping matter on model scores?}\label{sec:evidence}

We use $p=.90$ unless indicated otherwise. For each input we compute the complete draw probabilities. Gold coverage is the fraction of items whose labeled answer $y$ survives. Gold hit rate at $m$ draws averages $1-(1-F_y)^m$ across items. A change in a rate is reported in percentage points (pp). Intervals are pointwise paired 95\% bootstrap intervals. The observational unit depends on the task and is specified below.

\subsection{Swapping two arguments of a JSON call}\label{sec:route}

We mapped 32 intents from CLINC150 \citep{clinc} to legal calls of four tools. The model chooses the tool name first. It then generates either the resource before the action (R) or the action before the resource (A). A banking request, for example, can specify the pair \texttt{bill/pay} but not \texttt{fraud/pay}. Either order uses the same prompt and the same 32 calls. Each order defines a tree of legal next tokens. We scored both with Qwen2.5-1.5B-Instruct \citep{qwen} on 480 requests held out from the earlier intent and routing studies, 15 per intent.

\paragraph{Separating the two effects.}
For each order, mask illegal tokens, normalize and multiply the resulting probabilities along each complete path, without top-$p$. This gives two distributions $w^{\mathrm R}$ and $w^{\mathrm A}$ on the same calls. The native comparison changes both the distribution and the tree. To isolate the tree, take $w^{\mathrm R}$, sum its entries under each prefix of either order and apply local top-$p$ on both trees. Repeat with $w^{\mathrm A}$. These are two paired comparisons on the same requests. Their counts can overlap.

\begin{table}[htb]
\centering
\caption{Changing the field order on 480 held-out requests at $p=.90$. Changed counts requests where the trees keep different sets of calls. TV compares the two output distributions, averaged over all requests. R only and A only count requests where just that order keeps the correct call.}
\label{tab:orders}
\small
\begin{tabular*}{\linewidth}{@{\extracolsep{\fill}}lrrrrrr@{}}
\toprule
Comparison & Changed & Rate (\%) & 95\% interval (\%) & Mean TV & R only & A only\\
\midrule
Native orders & 367 & 76.5 & $[73.3,79.6]$ & 0.3848 & 41 & 32\\
Fixed $w^{\mathrm R}$ & 77 & 16.0 & $[12.9,19.2]$ & 0.0069 & 1 & 2\\
Fixed $w^{\mathrm A}$ & 110 & 22.9 & $[19.4,26.5]$ & 0.0086 & 3 & 2\\
\bottomrule
\end{tabular*}
\end{table}

\paragraph{Which calls disappear?}
The native orders gave different sets of possible calls on 367 requests (Table~\ref{tab:orders}). Even before truncation the two distributions differed by $.3821$ in mean total variation. The native comparison alone tells us little about the effect of grouping.

With probabilities fixed, changing the tree altered the support on 77 requests under $w^{\mathrm R}$ and 110 under $w^{\mathrm A}$. The two sets overlapped on 34 requests. Of the 153 affected requests, just eight gained or lost access to the correct call under either comparison. Neither comparison produced disjoint supports, and mean total variation stayed below $.01$. The fixed and native effects do not add. Appendix~\ref{app:route} traces a lost call and checks two other thresholds.

As a numerical check, we scored the two orders in separate batches for those eight requests and three fixed check cases. All 44 support sets at $p=.90$ were unchanged. We selected the eight after observing the changes, so this check cannot estimate stability on the full panel.

\paragraph{What does full coverage buy?}
Offline, Huffman restored the correct call on 79 requests relative to the native R tree and 98 relative to the native A tree, each at its own fixed distribution. In both comparisons the one-draw gold hit rate fell by about $1.1$\,pp. The new calls received too little probability to offset the loss on calls already accessible (Table~\ref{tab:calls}).

\subsection{How often does one contraction reach the optimum?}\label{sec:kl-data}

Four answers let us minimize KL over all 26 trees on every input. We used frozen CPU scores from Qwen2.5-1.5B-Instruct and LFM2.5-1.2B-Instruct \citep{lfm25} for 128 Belebele questions in three languages and 256 AG News articles \citep{bandarkar,zhang2015}. Four rotations gave $2\cdot4(3\cdot128+256)=5{,}120$ equally weighted model--presentation pairs. We reused the same scores throughout this exploratory comparison. The presentations share source items. See Appendices~\ref{app:four} and~\ref{app:numeric} for the split and the verification of the optima.

At $p=.90$ only one answer was reachable in 2,986 pairs. All four were reachable in 1,595, giving $J_*=0$ and an undefined ratio. On the other 539, contraction reduced KL every time and reached the minimum on 370 (Table~\ref{tab:contraction}). The largest observed ratios approached the sharp bounds even though the absolute gaps were small. The four maxima in the ratio and gap columns came from four different inputs.

\begin{table}[htb]
\centering
\caption{Distortion on the same 539 pairs with $1<k<4$ at $p=.90$. Ratios divide by the minimum KL over all trees for that pair. Each maximum is taken separately. The sharp factors in Theorem~\ref{thm:factor} range over all finite menu sizes.}
\label{tab:contraction}
\small
\begin{tabular*}{.98\linewidth}{@{\extracolsep{\fill}}lrrrrr@{}}
\toprule
Tree & Median ratio & Max.\ ratio & Sharp factor & Max.\ gap (nats) & At optimum\\
\midrule
Huffman & 1.0158 & 1.0512 & 1.0536 & .001311 & 0\\
One contraction & 1.0000 & 1.0202 & 1.0273 & .000268 & 370\\
\bottomrule
\end{tabular*}
\end{table}

\paragraph{Why did the head size matter?}
With two reachable answers the contraction shares the gain between both, producing $Q$ on all 368 pairs. With three, it was optimal on just two of 171. On these 171 inputs the sibling was always the second-ranked leaf, leaving leaf 1 unchanged. Only one tail leaf remained, so Theorem~\ref{thm:onecut} makes $w_2<9w_3$ decisive. The inequality held on 169 pairs, where a tree giving all three survivors proportional gains strictly improved on contraction. On the other two, conditioning was impossible and enumeration certified contraction as optimal. Thus even attaining $J_*$ need not mean realizing $Q$.

\begin{table}[htb]
\centering
\caption{Huffman alone across thresholds. Ratios use the same definition as Table~\ref{tab:contraction}. Each row selects its own pairs with $1<k<4$ from the same 5,120 inputs. The $.90$ row repeats the Huffman comparison above.}
\label{tab:ratios}
\small
\begin{tabular*}{.92\linewidth}{@{\extracolsep{\fill}}crrrrr@{}}
\toprule
$p$ & Pairs & Median & 95th percentile & Maximum & $C_1$\\
\midrule
$.70$ &820&1.0601&1.1287&1.1636&1.1889\\
$.80$ &766&1.0420&1.0914&1.1043&1.1157\\
$.90$ &539&1.0158&1.0427&1.0512&1.0536\\
$.95$ &371&1.0066&1.0196&1.0250&1.0259\\
$.99$ &165&1.0015&1.0041&1.0047&1.0050\\
\bottomrule
\end{tabular*}
\end{table}

The largest Huffman ratio declined as $p$ increased (Table~\ref{tab:ratios}). The set of nontrivial comparisons also shrank. The rows cannot establish a trend for individual inputs.

\subsection{How does the draw budget change the comparison?}\label{sec:gold}

On the four-choice tasks $s\le4$, so Theorem~\ref{thm:order} applies to every presentation at $.90$. The rank chain and Huffman gave identical draw distributions on every input. We compare them to a single flat nucleus over the four answers (Flat). To keep translations and answer rotations from dominating the results, we average within tasks, then weight the two tasks equally.

\begin{table}[htb]
\centering
\caption{Four-choice results in percent. Agreement uses an independent target from $w$. Coverage and hits use the benchmark answer. Raw draws from $w$ without truncation. Appendix~\ref{app:results} reports paired differences and the prespecified fitted-tree comparison.}
\label{tab:four}
\small
\begin{tabular*}{.95\linewidth}{@{\extracolsep{\fill}}llrrrr@{}}
\toprule
Model & Rule & Agreement & Coverage & One draw & Three draws\\
\midrule
Qwen & Flat &91.02&88.96&81.46&85.97\\
     & Huffman &90.70&90.28&81.21&86.02\\
     & Raw &89.78&100.00&80.54&86.37\\
\addlinespace
LFM & Flat &72.23&86.57&62.35&75.17\\
    & Huffman &71.02&92.94&61.51&75.45\\
    & Raw &70.03&100.00&60.74&75.74\\
\bottomrule
\end{tabular*}
\end{table}

Huffman covered more correct answers but hit fewer on one draw than Flat in both models (Table~\ref{tab:four}). At three draws the estimated differences changed sign. The Qwen interval still includes zero. For both models untruncated sampling had a higher three-draw hit rate than either tree. Greedy selection also beat both on a single draw.

The original study used a different control, a tree chosen on a separate fitting split to maximize coverage. The coverage gain over this tree had to reach one percentage point for each model. Qwen fell short at $+.879$\,pp, so the joint criterion failed (Appendix~\ref{app:results}). The favorable comparison against Flat cannot establish that claim.

\begin{figure}[htb]
\centering
\includegraphics[width=\linewidth]{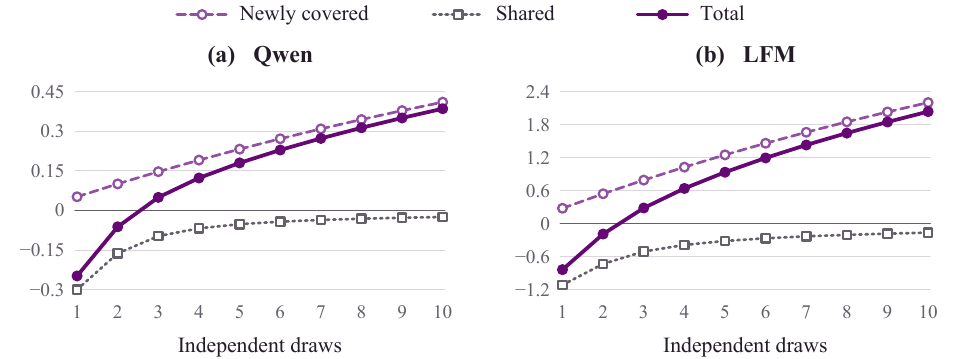}
\caption{Change in gold hit rate in percentage points, Huffman minus Flat, on the same four-choice prompts. Circles with dashed lines show contributions from newly covered answers. Squares show contributions where both trees keep the gold. The solid line is their sum. Points are analytic estimates at integer budgets. Vertical scales differ.}
\label{fig:draws}
\end{figure}

Figure~\ref{fig:draws} separates the two contributions using the original task denominators. On LFM, the newly covered gold answers contributed $+.279$\,pp at one draw. On answers both trees kept, the change was $-1.116$\,pp. At three draws the gain had grown to $+.792$\,pp and the loss had fallen to $.508$\,pp. Coverage counts each recovery in full, even if the newly reachable answer is still unlikely to be drawn.

\subsection{Where the one-draw guarantee stops applying}\label{sec:scale}

An observed loss against Flat does not show that Huffman minimizes agreement over every tree. On menus of 60 intent names, the size condition covered 157 of 375 nonsingleton heads for Qwen2.5-1.5B and 133 of 193 for Qwen2.5-3B. On full next-token distributions for 512 English sentence prefixes it covered only two of 501 nonsingleton heads (Appendix~\ref{app:scale}).

The reversal test in~\eqref{eq:reversal} applied to 55 of these prefixes. On each one the most probable token had weight at most $.10$ and the head was nonuniform. Removing that token at the root and using Huffman below the other child lowered model agreement by a median of $.440$\,pp. The test gives a competitor on actual model distributions. It leaves 444 of the 499 prefixes outside the size guarantee unresolved.

Huffman still minimized total variation on every prefix. It did so by retaining a mean of 148,078 of the 151,936 token IDs. A tree that preserves almost the whole vocabulary offers little reduction in the number of possible outputs. Conversely, the rank chain missed reachable tokens on 499 prefixes. In this regime the two constructions behave very differently.

\section{Related work and scope}\label{sec:related}

\paragraph{What changes when we change a tree?}
Hierarchical language models factor a word probability along a path \citep{mnih}. Huffman coding minimizes expected binary prefix code length \citep{huffman} and has been used for hierarchical softmax \citep{mikolov}. Geometric Huffman coding minimizes divergence to a target over dyadic laws generated from fair bits \citep{dyadic}. Here every original branch probability follows from the given leaf masses. A known observation about the Huffman queue \citep[proof of Lemma~5]{cicalese} lets us identify the sole cut that can be visited when the tail is nonempty.

\paragraph{Which distribution is being conditioned?}
Grammar constraints can alter relative probabilities before any top-$p$ cut. Two equally likely tokens with valid continuation probabilities $1$ and $.1$ remain tied under a mask allowing both. Conditioning on eventual validity assigns the first token probability $10/11$ \citep{park}. Our router takes the local mask as given. Each answer has one canonical path. Multiple spellings would require tracking their combined mass before interpreting a lost path as a lost answer.

For a fixed pruning rule, local and global normalization can differ \citep{gareev,kempton}. Equation~\eqref{eq:cond} separates that difference from the cost of excluding answers. We ask which groupings can make the conditional term vanish on the largest attainable support. This complements studies of truncation as desmoothing \citep{hewitt2022} and of the exclusion of human token choices \citep{garces}.

\paragraph{Which part of the bounds depends on the tree?}
On full head support the likelihood ratio against $w$ is at most $1+D/a$. Reverse Pinsker inequalities already bound KL in terms of this ratio and total variation \citep{sason,binette}. Theorem~\ref{thm:separation} identifies a tree attaining the upper envelope and compares it to trees missing an answer, which have a different total variation.

The scalar constant $C_j-1-\log C_j$ also appears in entropy bounds relative to uniformity \citep[Theorem~2, in nats]{cicalese} and in a bound for log likelihood ratios of bounded range \citep[supplement, Lemma~E.3]{dong}. Put $h=1+1/(j\kappa)$ and $L=1-D$. For $1<k<d$ the likelihood ratio of method $j$ to $Q$ on the head lies in $[L,Lh]$ and has mean one under $Q$. The chord of $x\log x$ on that interval at one bounds the conditional divergence by $\log L+D C_j$ \citep[Corollary~2]{binette}. Theorem~\ref{thm:factor} shows how to realize the sharp gap with two trees on the same source. One must reach the upper envelope and the other must be able to condition exactly.

\paragraph{Two related decision problems.}
\citet{bruno} studies aggregation into a prescribed number of groups by summing whole atoms. The conditional prefix and its KL cost give a lower bound there as well. A local cut can divide the gain from a single discarded atom. At $p=.8$ a flat split on $(4,4,1)/9$ gives $(1/2,1/2,0)$, while every sum of whole atoms is a multiple of $1/9$. \citet[Theorem~6]{song} use PARTITION to study a single nucleus with weights varying over intervals. Theorem~\ref{thm:hard} fixes all weights and asks for a tree realizing an entire prescribed law.

\paragraph{Which target is sampled?}
The weighted coverage objective of \citet[Eq.~15]{ji} specializes to~\eqref{eq:hit} with weights $w$. We compare laws generated by different trees at a common threshold. If only one match to a model target matters, choosing a maximizer of $w_i$ already achieves the best possible agreement $w_1$. With $m$ distinct guesses, the $m$ largest weights maximize their total mass. Neither decision requires a sampling tree.

\section{Conclusion}\label{sec:conclusion}
The order of two fields can decide whether a correct call is reachable even when its original probability stays fixed. For $2/3<p<1$ the KL comparison separates two decisions. Every minimizer keeps the entire reachable prefix. Among trees doing so, the cost depends on how the survivors share the discarded mass. Huffman concentrates the gain. One contraction spreads it, and exact conditioning spreads it proportionally over the entire prefix whenever a tree can realize that law.

Sharing the gain can raise agreement with an independent model draw while lowering the chance of hitting one particular answer. On labeled requests the additional access often carried little probability. Reporting which answers survive, how their probabilities change and how many draws are allowed makes these effects distinguishable.

\paragraph{Data and scope.}
We used existing datasets and public model weights. The routing schema was constructed for this study. We simulated dispatch without executing tools and report aggregate results without participant identifiers. The comparisons require complete scores and freedom to regroup answers. They do not estimate decoding latency.

\par\medskip\noindent\begin{minipage}{\linewidth}
\textbf{Version history.}\enspace
The \href{https://arxiv.org/abs/2612.03769v2}{earlier version of this preprint} established the reachability and Huffman allocation results and studied single and repeated draws. A shorter treatment of reachability, sharp KL bounds and exact conditioning was submitted to IEEE ISIT 2027 under the title \textquotedblleft Sharp KL Bounds and Exact Conditioning in Hierarchical Nucleus Sampling.\textquotedblright{} This version also develops the agreement comparison, relates it to contraction and evaluates field order and labeled hits.
\end{minipage}\par

\paragraph{Acknowledgments.}
OpenAI Codex assisted with derivations and proof checks in Sections~\ref{sec:support}--\ref{sec:utility} and their appendices, including deriving the reduction in Theorem~\ref{thm:hard}. It assisted with experimental design, implementation, model inference and analysis for Section~\ref{sec:evidence}, prepared the figures, checked literature and drafted and revised the text throughout. ChatGPT suggested the contraction in Theorem~\ref{thm:contract} and the additive bound in Theorem~\ref{thm:factor}.

\pdfbookmark[1]{References}{refs}
\bibliographystyle{colm2026_conference}
\bibliography{references}
\clearpage
\appendix
\section*{Guide to the Appendices}\label{guide:appendices}
\addcontentsline{toc}{section}{Guide to the Appendices}
To check which answers Huffman keeps, start with Appendix~\ref{app:queue}. Appendices~\ref{app:separation}--\ref{app:additive} prove the separation and degree results and construct the sharp examples. For the scan and the reduction from PARTITION, see Appendix~\ref{app:exact}. Appendix~\ref{app:order} treats equality and reversals in one-draw agreement.

Appendix~\ref{app:route} traces a correct call lost when two fields exchange places. Appendix~\ref{app:four} describes the four-choice inputs and paired label comparisons. Appendix~\ref{app:scale} covers the larger menus. For numerical certification of the four-choice optima, see Appendix~\ref{app:numeric}.
\section{Huffman allocation and sharp distortion bounds}\label{app:huff}

\subsection{The only pruning split the sampler can reach}\label{app:queue}
We first prove the law asserted in Theorem~\ref{thm:huff}. The relevant property of a Huffman queue is the size of its composite entries \citep[proof of Lemma~5]{cicalese}. After a merge of masses $x\le y$, the new entry and all untouched entries weigh at least $y$. Therefore the larger input of every previous merge was at most $x$. In the queue immediately before the merge of $x$ and $y$, each composite entry weighs at most $2x$.

Suppose that the split corresponding to this merge would remove $x$. Then
$y\ge\kappa x>2x$. Every entry except the selected $x$ weighs at least $y$ and must be a singleton. If there are $j$ such entries, their weights exceed those of all leaves contained in $x$. They are exactly the first $j$ leaves. Hence
\[
 y=w_j,\qquad x=S_{j+1},\qquad w_j\ge pS_j .
\]
In particular $k\le j<d$. This reasoning applies even to splits that the sampler never visits.

When $k=d$ there is no such split. Otherwise $0<D<a$. While at least two blocks of tail leaves remain, their masses are smaller than any head weight, so Huffman first builds one block for the whole tail. The next merge joins it to a leaf of weight $a$. That leaf alone meets the threshold and would receive $a+D$ if this were the only cut encountered.

Any later merge sees a composite block containing both the entire tail and this head leaf. If a later merge allowed pruning, the composite block would have to be the lighter input $x$. At most $k-1$ singleton leaves could then remain outside it, contradicting $j\ge k$. Thus no ancestor of the tail merge, or other later split, can prune. Every earlier merge lies inside the discarded tail. This proves the formula for $H$ for all queue tie rules. Equation~\eqref{eq:tv} and Proposition~\ref{prop:head} now give the minimum TV distance.

\subsection{Full support and the cost of one missing leaf}\label{app:separation}
We prove Theorem~\ref{thm:separation}. If the head survives, define $g_i=F_{T,i}-w_i$ for $i\le k$. Then $g_i\ge0$ by~\eqref{eq:path} and $\sum_{i\le k}g_i=D$. In particular $g_i/w_i\le D/a$. This likelihood ratio constraint gives a reverse Pinsker bound \citep{sason,binette}. We give the argument to track equality. Define
\[
 \phi(t)=(1+t)\log(1+t)/t\quad(t>0),\qquad \phi(0)=1 .
\]
The numerator is zero at the origin with derivative one. Its second derivative $1/(1+t)$ is positive, so the secant slope $\phi$ from zero increases strictly. Therefore
\begin{equation}\label{eq:secant}
 J(T)=\sum_{i\le k} g_i\phi(g_i/w_i)\le D\phi(D/a)=(a+D)\log(1+D/a)=J_H .
\end{equation}
Here Theorem~\ref{thm:huff} gives the last equality. For $D>0$ every positive gain must satisfy $g_i/w_i=D/a$ for equality. Since $g_i\le D$ and $w_i\ge a$, this is equivalent to assigning the entire gain to one leaf of weight $a$. If $D=0$, all gains vanish.

Now suppose that a head leaf is missing. The surviving mass is at most $1-D-a$. By~\eqref{eq:cond},
\[
 J(T)\ge-\log w(A_T)>1-w(A_T)\ge D+a\ge D/(1-p).
\]
For $D>0$, monotonicity gives $J_H\le D\phi(1/\kappa)=D(-\log p)/(1-p)$. Division yields~\eqref{eq:margin}, which exceeds one since $p>2/3$. For $D=0$ the lost leaf alone costs at least $a>0=J_H$. The infimum follows from Appendix~\ref{app:relative}.

\subsection{Reducing the degree without changing the output}\label{app:degree}
To prove Corollary~\ref{cor:degree}, consider any reached split in a tree with support $[k]$. Every retained child has a surviving descendant because the tree is finite and some child is retained at every split. Each such child therefore weighs at least $a$. Only tail leaves can be lost. Group the discarded children into one block of mass $t\le D$, omitted when empty. With just one retained child that child still comes first and reaches the threshold. The new binary split has the same effect.

Otherwise, let $x$ be the smallest retained mass, choosing the last retained child in case of a tie. Let $B$ be the sum of all other retained masses. The original shortest prefix gives $B<p(B+x+t)\le B+x$. Thus
\[
 B<\kappa(x+t)\le(\kappa+1)x,\qquad x>(1-p)B,
\]
where $\kappa t\le a\le x$. A split into blocks of masses $B,x$ and, if present, $t$ retains precisely $B,x$, since $B\ge x>t$. Within $B$, group its original children in any binary tree. Each original child weighs at least $x$ and no intermediate split can discard more than $(1-p)B$. Hence no such split prunes. The probability of reaching an original child of mass $z$ inside $B$ conditional on reaching the split is $(B/(B+x))(z/B)=z/(B+x)$, as before.

Recurse on the original retained children and use any binary tree for the discarded block. Every original survivor has the same path probability and each new split has at most three children. This constructs one representation for each full-head law. The argument uses $t\le D$ and does not restrict the degree of other optimal representations.

\subsection{One family for both relative bounds and strict separation}\label{app:relative}
For Theorem~\ref{thm:factor}, equation~\eqref{eq:chain} gives $J_j/J_*<C_j$ in the interior. At $k=1$ both ratios equal one, strictly below $C_j=\phi(1/(j\kappa))$. At $k=d$ the ratios are undefined.

Fix $p$ and let $k=2^n$, $n\ge1$. Set $D=1/(k\kappa+1)$ and take $k$ leaves of mass $a=\kappa D$ each and $k$ of mass $D/k$ each. Their total is $ka+D=1$. Before rank $k$ the suffix contains at least two equal head weights. At $k$ the share is exactly $p$. Thus~\eqref{eq:head} gives the specified $k$. Once Huffman joins $D$ to one $a$, there are an odd number $k-1$ of singletons of mass $a$ left. Since $a<a+D<2a$, the singletons merge in pairs until the last joins $a+D$. Thus $b=a$ regardless of ties. Both costs equal $C_jD$ for their respective $j$.

For a competing tree pair each head leaf with one tail leaf. Above the pairs use a balanced binary tree on $k$ equal masses. Each split there keeps both children, while within each pair $a/(a+D/k)>p$. Each head leaf receives $1/k=a/(1-D)$, giving $J_*=-\log(1-D)$ by~\eqref{eq:cond}. Since $D\downarrow0$ and $-\log(1-D)/D\to1$, both ratios tend to their stated suprema. In general $1\ge ka+D\ge(k\kappa+1)D$, so the absolute costs in~\eqref{eq:chain} tend to zero as the head grows at fixed $p$.

For the infimum in Theorem~\ref{thm:separation}, set $x=a+D$. If $k\ge\kappa+2$, then $x=(\kappa+1)/(k\kappa+1)\le1-p$. A binary root can discard one head leaf and the whole tail in a block of mass $x$. Use Huffman on the remaining $k-1$ equal leaves, all of which survive by Theorem~\ref{thm:huff}. Then $J(T)=-\log(1-x)$ and $J_H=x\log(1/p)$. Their ratio approaches $1/(-\log p)$ as $x\downarrow0$.

\subsection{Attaining the additive maxima on small menus}\label{app:additive}
For $1<k<d$ the gap in Theorem~\ref{thm:factor} is at most $C_jD+\log(1-D)$ by~\eqref{eq:chain}. The derivative of this upper bound, $C_j-1/(1-D)$, changes sign from positive to negative at $D=1-1/C_j$. The maximum value is $C_j-1-\log C_j>0$. The endpoint cases $k=1,d$ have zero gap.

Use this maximizing $D$, and write $R=j\kappa$ and $q=R/(R+1)$. Then $C_j=-\log q/(1-q)$ is the average of $1/t$ on $[q,1]$. Strict convexity places it above the midpoint value and below the mean of the endpoint values. Substituting $D=1-1/C_j$ gives
\[
 \frac{2}{1+q}<C_j<\frac{1+q}{2q},\qquad
 \frac{1}{2(R+1)}<D<\frac{1}{2R+1}.
\]
Take one leaf of mass $h=1-(R+1)D$, then $j$ leaves of mass $a=\kappa D$ and one of mass $D$. They sum to one and the two bounds give $D<a\le ja=RD<h<1/2$. Thus rank one fails the suffix test, and among the equal leaves only the last passes, with equality. Huffman joins $D$ to an $a$. For $j=2$, the other $a$ becomes its sibling since $h>2a>a+D$. Hence $J_j=C_jD$ in either construction.

A competing root splits into masses $h,ja,D$. Neither of the first two reaches $p$ alone, and together they exceed $p$ since $h+ja>\kappa D$. Split $ja$ equally when $j=2$. Only the root prunes. The resulting law is $Q$, so the same input attains both sides needed for the gap. This completes the proof of~\eqref{eq:sharp}.

\section{Exact conditioning under local truncation}\label{app:exact}
Assume $2/3<p<1$ and $1<k<d$. We use two consequences of the support results. First, for any subset of leaves, scaling all their masses by the same positive factor preserves conditional shares and suffix comparisons within the subset. Second, a group of sorted weights can survive intact on some tree if and only if each weight except the last is strictly less than $\kappa$ times the sum of those following it in the group. Necessity follows from Proposition~\ref{prop:head} after normalization. Sufficiency follows from Theorem~\ref{thm:huff} on that same distribution. For a singleton the test is empty.

\subsection{Why the first rank is different}\label{app:tests}
We prove Theorem~\ref{thm:onecut}. Suppose a tree realizes $Q$ with only one cut. Every head leaf gains strictly since $D>0$, so each has the cut on its path by~\eqref{eq:path}. Every tail leaf is lost there as well. The cut is therefore at the root. Each retained child contains only head leaves and keeps all of them.

Suppose the test fails at some $2\le i<k$, and put $s_i=\sum_{\ell=i+1}^k w_\ell$. Then $w_i\ge\kappa s_i$ and $s_i\ge a>D$. A retained child containing both a leaf from $[i]$ and a later leaf would fail the intact-group test. Indeed, its last member of $[i]$ in rank order weighs at least $w_i$ and the remaining leaves in that child weigh at most $s_i$ together. Thus every child meeting $[i]$ contains only such leaves. Each outweighs every later group and every discarded child. Their combined mass is at least $i\kappa s_i\ge2\kappa s_i>\kappa(s_i+D)$. They reach the cutoff before any later head leaf can survive, a contradiction.

Conversely, $D\le(1-p)(a+D)\le1-p$. If the inequalities hold from rank 1, split the root into the head and the tail. The head alone reaches $p$. Give it a binary Huffman subtree, which keeps it intact. If only rank 1 fails, split into leaf 1, leaves 2 through $k$ and the tail. The three masses are in decreasing order since $w_1\ge\kappa\sum_{i=2}^k w_i$ and $a>D$. Also $w_1<p$ since $k>1$. Thus exactly the first two children survive. The second stays intact under Huffman by~\eqref{eq:onecut}. In both constructions any binary tree can carry the discarded tail. The only cut multiplies the head weights by $1/(1-D)$. When the tail is a single leaf, two cuts are impossible because distinct visited cuts discard disjoint nonempty sets.

\paragraph{Why can a binary tree gain nothing from extra cuts?}
The first construction proves sufficiency. For necessity keep only the surviving paths of a binary realization and contract unary nodes. Each remaining fork originally retained both children, so both original conditional shares were strictly below $p$. For a child with original leaf set $B$ of a fork with leaf set $V$, the original share $w(B)/w(V)$ equals its share of final output mass, since neither child was pruned there. By the assumed law $Q$ this is $w(B\cap[k])/w(V\cap[k])$. Removing discarded paths and contracting unary nodes does not change these surviving sets. Thus all forks still keep both children when weighted by the head alone. The intact-group test on $[k]$ gives the inequalities from rank 1. Algorithm~\ref{alg:scan} evaluates both ranges without first storing the suffix sums.

\subsection{Why multiple cuts rarely change feasibility}\label{app:generic}
For Corollary~\ref{cor:generic}, follow the sole retained child of a realization of $Q$ until a split $v$ retains at least two children. Such a split exists since $k>1$, and it is reached with probability one. For each retained child with leaf set $B$, put $B'=B\cap[k]$. The output mass in that child equals both $w(B)/K(v)$ and $w(B')/(1-D)$. Thus the fractions $w(B')/w(B)$ are identical.

If the common fraction is one, bring these intact groups to a new root with a single tail block. The tail comes last since $D<a$. The sum of the retained masses before the last of them was strictly below $pM(v)\le p$. A change of tie order leaves this sum unchanged. Together they weigh $1-D\ge p$. Thus the new root alone cuts, and the old intact subtrees give $Q$.

If the fraction is less than one, two disjoint retained groups $B,C$ with survivor sets $B',C'$ satisfy
\[
 w(B')w(C)=w(C')w(B).
\]
Both survivor sets are nonempty and proper. For fixed sets transfer mass from a lost leaf in $B$ to a survivor in $B$, holding the other coordinates and the pair sum fixed. Only the left side changes, with strictly positive slope $w(C)$. On each such line in the simplex there is at most one equality point. Fubini's theorem gives relative measure zero, and there are only finitely many choices of the four sets. Restricting to sorted weights cannot enlarge this null set. The example in Section~\ref{sec:exact} shows why an exception is necessary.

\subsection{Three reachable answers and an integer partition}\label{app:partition}
We prove Theorem~\ref{thm:hard}. A certificate lists a rooted tree and its leaf labels. With no unary nodes the number of vertices is at most $2d-1$. A verifier checks the tree and the leaf bijection, then scales the input weights by the product of their denominators. Its bit length is at most the sum of the input denominator lengths. All subtree masses and retained sums are integers bounded by this product. Sorting, applying the given tie rule and checking the cutoff require polynomial time. Each output probability is zero or a product of at most $d-1$ ratios of these integers. Its numerator and denominator have polynomial bit length even without cancellation. Comparing each coordinate to $Q$ by cross multiplication proves membership in NP without evaluating logarithms.

\paragraph{The source.}
Take a nonempty instance of PARTITION on positive integers \citep[problem~20]{karp}. Doubling all entries preserves the answer and gives an even total $2N$, with $N$ a positive integer. Use the resulting integers as the tail weights. Append three head weights
\begin{equation}\label{eq:reduction}
 Z=3\kappa N,\qquad Y=\kappa(Z+N-\tfrac12),\qquad X=Y+Z.
\end{equation}
Normalize by $2X+2N$. These rationals have polynomial encoding length since $p$ is fixed. Work in the unnormalized units. We have $Z>2\kappa N$ and
\[
 Y-(Z+2N)=(\kappa-1)Z+(\kappa-2)N-\kappa/2>0,\qquad
 X-\kappa(Z+2N)=\kappa(2N-\tfrac12)>0 .
\]
The first sign uses $Z=3\kappa N$, $\kappa>2$ and $N\ge1$. The first rank fails the suffix test because $X=Y+Z$. The second fails since $Y<\kappa(Z+2N)$. The third succeeds since $Z>\kappa(2N)$. Thus $k=3$ in the order $X,Y,Z$.

\paragraph{From a partition to a tree.}
Given two tail groups of mass $N$ each, form equal root children $X+N$ and $Y+Z+N$. Both survive. The first keeps $X$ alone since $X>\kappa N$. Split the second into $Y,Z,N$. The largest alone falls short because $Y<\kappa(Z+N)$, but $Y+Z\ge\kappa N$ suffices. Each half of the tail may be a binary subtree. The first group now outputs $X$ with total probability $1/2$, and the second divides the remaining half between $Y$ and $Z$ proportionally. Since $X=Y+Z$, this gives $Q$ with degree at most three.

\paragraph{From a tree to a partition.}
Consider, as in Appendix~\ref{app:generic}, the first reached split retaining at least two children. All three head leaves must still be present, and every retained child contains at least one. No assumption is needed on the degree or on how much tail has survived so far.

If the child carrying $Z$ contains neither $X$ nor $Y$, every child carrying $X$ or $Y$ comes first since $Y>Z+2N$. Together these earlier children have mass at least $X+Y>\kappa(Z+2N)$ and so exclude $Z$, even if they form one child. If $Z$ shares its child with $X$ alone among the other head leaves, $X>\kappa(Z+2N)$ suffices to exclude $Z$ within that child by Proposition~\ref{prop:head}. All three head leaves cannot share one child, since another retained child would have no head leaf.

The retained groups must therefore weigh $X+u$ and $Y+Z+t$ for disjoint integer tail sums $u,t$. Losses before or at this split leave only $u+t\le2N$. In the second group $Y$ is the largest leaf. For $Z$ to survive at all, Proposition~\ref{prop:head} requires $Y<\kappa(Z+t)$, hence $t>N-1/2$. Integrality gives $t\ge N$. The split is reached with probability one and $Q$ assigns half to each group. Their original masses must coincide. Since $X=Y+Z$, this gives $u=t$. Together the inequalities force $u=t=N$, producing an equal partition. Positivity leaves no tail weight unaccounted for. This proves both directions for the restricted and unrestricted degree problems.

\section{A sharp condition for one-draw agreement}\label{app:order}

\subsection{From retained means to the whole tree}\label{app:local}
We prove Theorem~\ref{thm:order}. Fix $w,p$ as there and a nondecreasing convex $u$. Subtract the common baseline $u(a)$ and put
$h(x)=\max\{u(x)-u(a),0\}$. The function $h$ is nondecreasing and convex as the maximum of two nondecreasing convex functions. On the head $h(w_i)=u(w_i)-u(a)$, and at weights at most $a$ it vanishes. By Proposition~\ref{prop:head} both laws are supported in the head. By Theorem~\ref{thm:huff} the change from $w$ to $H$ moves mass only among weights at most $a$. It follows that
\begin{equation}\label{eq:baseline}
 U_u(F_T)-U_u(H)=\sum_i F_{T,i}h(w_i)-\sum_iw_i h(w_i).
\end{equation}

\paragraph{What is the contribution of one split?}
For a node $v$, let $\mu_v$ be the mean of $h(w_i)$ over its descendants with probabilities $w_i/M(v)$. At an internal node, $\mu_v^+$ and $\mu_v^-$ denote the corresponding means over the retained and discarded child subtrees, respectively, using original leaf weights normalized separately on each side. Use $\mu_v^-$ only when the discarded mass is positive. These means include every descendant before any later cuts.

Let $P_T(v)$ be the visit probability in~\eqref{eq:local} and let $C_v$ contain the retained children. Since $P_T(c)=P_T(v)M(c)/K(v)$ for $c\in C_v$, grouping the numerator of $\mu_v^+$ by child gives
\[
 P_T(v)\mu_v^+=\sum_{c\in C_v}P_T(c)\mu_c .
\]
Subtract $P_T(v)\mu_v$ from both sides and sum over internal nodes with $P_T(v)>0$. Each reached internal node except the root appears once as child and once as parent. The remaining terms are the leaf means with weights $F_{T,i}$ and the negative root mean. Hence~\eqref{eq:baseline} becomes
\begin{equation}\label{eq:tel}
 U_u(F_T)-U_u(H)=\sum_{v}P_T(v)(\mu_v^+-\mu_v).
\end{equation}
At a split with retained mass $K=K(v)$ and discarded mass $L=M(v)-K>0$, the difference in parentheses is $(L/M(v))(\mu_v^+-\mu_v^-)$ by averaging the two means. Without a cut it is zero.

\paragraph{The sign of each contribution.}
A split discarding only tail leaves has $\mu_v^-=0$. Otherwise $L\ge a$ and $K\ge\kappa L$. Let $B$ be the retained descendants and put $x_i=\max(w_i,a)$. Then $h(x_i)=h(w_i)$. With $n$ retained head leaves and retained tail mass $K_2$, Cauchy--Schwarz gives
\begin{equation}\label{eq:average}
 \bar x=\frac{\sum_{i\in B}w_i x_i}{K}
 \ \ge\ \frac K{\sum_{i\in B} w_i/x_i}
 =\frac K{n+K_2/a}\ge \frac K{k-1+\tau}\ge L.
\end{equation}
Indeed, the product of the sums of $w_i x_i$ and $w_i/x_i$ is at least $K^2$. The denominator is positive since $K>0$. The last two steps are~\eqref{eq:harmonic}. Each discarded weight is at most $L$. Jensen's inequality and monotonicity yield $\mu_v^+\ge h(\bar x)\ge h(L)\ge\mu_v^-$. Substitution in~\eqref{eq:tel} proves the utility comparison.

\paragraph{When can a lost head leaf give equality?}
For $u(x)=x$, $h$ is strictly increasing on $[a,1]$. If dropping a head leaf makes no contribution, then $\bar x=L$. Equality throughout~\eqref{eq:average} requires $K=\kappa L$, $k-1+\tau=\kappa$, $n=k-1$, $K_2=D$ and all retained $x_i$ equal to $L$. The split therefore accounts for the entire menu. It drops exactly one head leaf of weight $L$. If $D>0$, a retained tail leaf gives $L=a$. If $D=0$, all retained weights and the discarded weight equal $L$, again giving $L=a$. In both cases the head is uniform at the boundary. Conversely, for a uniform head all possible outputs have the same original weight, so all utilities tie.

Outside this exceptional case every lost head leaf forces a strict contribution at the first cut on its path. If none is lost, formula~\eqref{eq:full} for $u(x)=x$ gives equality exactly when all weights above $a$ stay unchanged. To see why the same criterion rules out a missing head leaf, a strict cut has $\mu_v^+>0$ and contains a descendant of weight above $a$. Such a descendant is either lost or strictly amplified by~\eqref{eq:path}. In the exceptional case there are no weights above $a$, so the criterion remains valid.

\subsection{Sharpness and the role of convexity}\label{app:reverse}
For the last assertion of Theorem~\ref{thm:order}, fix a feasible triple with $s=k+\tau>1+\kappa$. Then $k\ge3$ because $\tau\le1/\kappa$ and $\kappa>2$. Choose
\[
 0<\varepsilon<(s-1-\kappa)/\kappa.
\]
Give the first head leaf weight $1+\varepsilon$, the other $k-1$ head leaves weight one each and a single tail leaf weight $\tau$ if $\tau>0$. Divide by $s+\varepsilon$. The largest weight is below $1/(1+\kappa)=1-p$ by the choice of $\varepsilon$. For each rank $2,\ldots,k-1$ at least two unit weights remain. At rank $k$ the share is $1/(1+\tau)\ge p$, so the specified $k$ and $\tau$ are attained. Splitting the tail further leaves these facts unchanged.

The tree in~\eqref{eq:reversal} drops the first leaf. In general, for $2/3<p<1$, if $w_1\le1-p$ and the head is nonuniform, $k\ge2$ and $w_1>a$. The conditional menu on the remaining leaves has head $2,\ldots,k$ by~\eqref{eq:head}. Its Huffman tree puts the scaled tail gain on a leaf of original weight $a$. Thus $(1-w_1)A(G)=\sum_{i=2}^k w_i^2+aD=A(H)-w_1^2$. This proves~\eqref{eq:reversal} and strict reversal for the constructed family. The guarantee concerns all distributions with the given summaries. For instance, on a uniform menu with $d>1/(1-p)$ the test fails but all trees tie in agreement.

Convexity matters when comparing different supports. At $p=.90$ and $w=(.73,.10,.09,.08)$ the head is the full menu, so $H=w$. Isolate leaf~2 first. The complement reaches $.90$ and its Huffman subtree keeps all three remaining leaves, since $.73/.90$ and $.09/.17$ are below $.90$. For $u(x)=\mathbf 1\{x\ge .10\}$ the new mean is $73/90<.83=U_u(H)$. This nondecreasing step function violates the convexity assumption.

\subsection{When the rank chain agrees with Huffman}\label{app:rank}
The rank chain separates leaf $i$ from all later leaves at step $i$. For $i<k$ the singleton share $w_i/S_i$ is below $p$ by definition. Under the condition of Theorem~\ref{thm:order},
\[
 S_i\le(k-i+1)w_i+D\le(k-i+1+\tau)w_i\le s w_i\le w_i/(1-p).
\]
The first inequality counts $k-i+1$ head weights. Equality throughout is possible only for $i=1$, a uniform head and $s=1/(1-p)$. In all other cases the singleton share exceeds $1-p$. Both children survive at every step before $k$. At $k$ the singleton receives $a+D$ if a tail remains, and otherwise it already has weight $a$. This is the Huffman allocation up to the choice of a tied recipient. At the exceptional endpoint the complement reaches $p$ at the root and the chain drops leaf~1.

The boundary can occur with a nonempty tail. At $p=11/16$ take weights proportional to $(5,5,5,1)$. Then $k=3$ and $s=3+1/5=1/(1-p)$. The head alone is uniform. In contrast, at $p=.70$ the weights proportional to $(5,4,4,1)$ give $s=3.25<10/3$, although $d=4>10/3$ and replacing $\tau$ by its upper bound $1/\kappa$ would also fail the test.

\section{Field order under a finite JSON grammar}\label{app:route}
\subsection{Which calls compete at each split?}\label{app:grammar}
Section~\ref{sec:route} compares two token trees for the same 32 semantic calls. Each call has a name and two string arguments. We fixed the mapping from CLINC150 labels to calls before collecting scores. The tool names are banking, cards, dining and home. For example, the intent \texttt{pay\_bill} maps to banking, bill and pay. Each row of Table~\ref{tab:grammar} specifies the actions allowed for a resource. The dispatcher compares all three values. A correct tool with a wrong argument counts as a miss.

\begin{table}[htb]
\centering
\caption{The routing grammar. Each resource permits exactly the actions listed. Each tool admits eight semantic calls.}
\label{tab:grammar}
\small
\begin{tabular*}{.91\linewidth}{@{\extracolsep{\fill}}lll@{}}
\toprule
Tool & Resource & Legal actions\\
\midrule
banking & account & freeze, balance, history, transfer\\
        & bill & due, pay, balance\\
        & fraud & report\\
\addlinespace
cards   & limit & check, change\\
        & score & check, improve\\
        & rewards & balance, redeem\\
        & damage, loss & report\\
\addlinespace
dining  & reservation & book, confirm, cancel, availability\\
        & restaurant & recommend\\
        & recipe, calories, ingredients & lookup\\
\addlinespace
home    & calendar, tasks, shopping & read, update\\
        & music & play, next\\
\bottomrule
\end{tabular*}
\end{table}

\paragraph{Selection and prompt.}
For each in-scope request in the test split of \texttt{data\_full.json} at CLINC150 revision \texttt{828f809}, its key is the SHA-256 digest of \texttt{intent-menu-v1|} followed by the decimal zero-based test index in UTF-8. Within each selected label we ordered the 30 requests by key. The pilot uses the first two. The earlier intent panel uses the first 15. We took all 15 remaining requests per label, checking disjointness from the earlier 900 requests both by key and by text after case folding and whitespace normalization. The main comparison, thresholds and within-label bootstrap were specified locally before scoring these 480 requests. The labels, checkpoint and dataset are shared with the pilot.

\par\medskip\noindent\begin{minipage}{\linewidth}
The first three lines below form one line with spaces. The list expands to one line per tool. The prompt ends in a newline.
\small
\begin{verbatim}
Route this request to exactly one tool. Return one JSON object with a
name and an arguments object containing resource and action. Both arguments
are required. Use only a listed resource/action pair for the selected tool.
{tool}: {resource/action pairs}
Request: {request}
JSON:
\end{verbatim}
\end{minipage}\par\medskip

We sorted tool names and, within each tool, the literal resource/action strings by the SHA-256 digest of the hexadecimal request key, a vertical bar and that string. Pairs are separated by a comma and one space. Both prompts describe the resource first. This wording can favor one order.

\paragraph{Scoring.}
The two responses for a bill payment differ only in argument order. Each ends with a newline.
\par\smallskip\noindent\begin{minipage}{\linewidth}
\small
\begin{verbatim}
{"name":"banking","arguments":{"resource":"bill","action":"pay"}}
{"name":"banking","arguments":{"action":"pay","resource":"bill"}}
\end{verbatim}
\end{minipage}\par\medskip

We used the Q8\_0 checkpoint and the CPU backend of \texttt{llama.cpp} build \texttt{b11669} at temperature one, without a chat template or extra special tokens. Each order uses one tokenization per call. We checked that each path extends the prompt and that all paths within an order are prefix-free. We batched shared prefixes and read the scores at each fork. Within each order, a forced token has probability one. At a fork, subtract the maximum legal log score, exponentiate and normalize over legal children. Multiplying down the tree gives the original leaf probabilities. We reconstructed each conditional by summing these leaf probabilities, with mass ties favoring the least descendant call index.

We computed both orders under each reference on the same requests, using 10,000 paired resamples within the 32 labels, 15 requests per label with replacement, and NumPy PCG64 seed 20261219. Each label has equal weight. The resampling holds all scores and prompts fixed.

\paragraph{Sensitivity to the checkpoint.}
We rescored the original 64 pilot prompts with Qwen2.5-0.5B-Instruct in Q8\_0, using the same paths and grammar. At $p=.90$ the two native orders gave different supports on 54 requests for 0.5B and 48 for 1.5B. Holding the R probabilities fixed gave 25 changes for 0.5B and 12 for 1.5B. Holding the A probabilities fixed gave 25 and 16. These comparisons reuse prompts and a model family. They provide no estimate of a scaling trend.

\paragraph{Numerical sensitivity.}
For the 480 requests we replayed both trees under both distributions at three thresholds using 80-digit arithmetic on the stored scores. All 5,760 support comparisons agreed with the original calculation. A separate check reran 18 individual paths without batching the competing calls. Six of 45 branch log scores differed, by at most $.1454$ nats. Arithmetic agreement on frozen scores does not guarantee identical supports after changing the inference batch.

\subsection{Why could the router no longer return the bill balance?}\label{app:flip}
We examined the first request in the fixed evaluation order for which either fixed distribution gave a change in gold access. We chose this illustration rule during scoring. The correct call asks the banking tool for the balance of a bill. Its probability under $w^{\mathrm A}$ was $.03430$. Both trees selected banking with probability one after truncation.

On the R tree, the account resource took $.856$ of the banking mass. It fell short of $.90$, so the sampler also kept the bill resource. Within bill, the leading action, pay, took only $.739$ of the mass. The second action, balance, again survived. After the two local normalizations the chance of drawing the correct call was $.03482$.

On the A tree, balance survived as an action. Now the bill competed directly with the account for that action. The account alone took $.961$ of the balance mass. The sampler stopped there, leaving the bill with zero probability.

\begin{table}[htb]
\centering
\caption{Field-order sensitivity on the same 480 requests as Table~\ref{tab:orders}. Each row compares the R and A trees. The last two columns count correct calls retained in just one order.}
\label{tab:thresholds}
\small
\setlength{\tabcolsep}{4pt}
\begin{tabular*}{\linewidth}{@{\extracolsep{\fill}}clrrrrrr@{}}
\toprule
$p$ & Comparison & Changed & Rate (\%) & 95\% interval (\%) & Mean TV & R only & A only\\
\midrule
$.80$ & Native orders & 320 & 66.7 & $[63.1,70.2]$ & 0.3864 & 52 & 37\\
 & Fixed $w^{\mathrm R}$ & 52 & 10.8 & $[8.3,13.5]$ & 0.0127 & 2 & 3\\
 & Fixed $w^{\mathrm A}$ & 57 & 11.9 & $[9.2,14.8]$ & 0.0132 & 1 & 4\\
\addlinespace
$.95$ & Native orders & 393 & 81.9 & $[78.8,84.8]$ & 0.3832 & 31 & 30\\
 & Fixed $w^{\mathrm R}$ & 135 & 28.1 & $[24.4,31.9]$ & 0.0039 & 2 & 4\\
 & Fixed $w^{\mathrm A}$ & 161 & 33.5 & $[29.6,37.5]$ & 0.0061 & 4 & 5\\
\bottomrule
\end{tabular*}
\end{table}

Raising $p$ from $.80$ to $.95$ led to more support changes under both fixed laws but smaller mean total variation (Table~\ref{tab:thresholds}). The extra differences involved little probability mass in aggregate.

\subsection{How much mass reaches the recovered calls?}\label{app:recover}
Table~\ref{tab:calls} fixes each law and compares Native with Flat, Huffman and untruncated sampling (Raw).

\begin{table}[H]
\centering
\caption{Offline grouping of the 32 calls at $p=.90$. Each block holds the leaf probabilities fixed. Count is the mean number of survivors, mass their original probability in percent, KL the mean divergence in nats and gold the number of reachable correct calls out of 480. The last columns give gold hit rates in percent.}
\label{tab:calls}
\small
\begin{tabular*}{\linewidth}{@{\extracolsep{\fill}}llrrrrrr@{}}
\toprule
Law & Tree & Count & Mass & KL & Gold & One draw & Three draws\\
\midrule
R & Raw & 32.00 & 100.00 & 0.0000 & 480 & 46.33 & 61.07\\
 & Native & 2.76 & 94.83 & 0.0541 & 354 & 47.96 & 60.49\\
 & Flat & 2.58 & 94.98 & 0.0520 & 354 & 47.99 & 60.76\\
 & Huffman & 17.87 & 98.97 & 0.0106 & 433 & 46.83 & 60.84\\
\addlinespace
A & Raw & 32.00 & 100.00 & 0.0000 & 480 & 41.86 & 56.83\\
 & Native & 2.87 & 94.08 & 0.0621 & 345 & 43.47 & 56.16\\
 & Flat & 2.74 & 94.50 & 0.0571 & 349 & 43.41 & 56.49\\
 & Huffman & 20.45 & 98.98 & 0.0105 & 443 & 42.36 & 56.58\\
\bottomrule
\end{tabular*}
\end{table}

For R, the newly accessible correct calls contributed $+.316$\,pp to the one-draw change from Native to Huffman. Calls retained by both contributed $-1.443$\,pp. For A the contributions were $+.398$ and $-1.515$\,pp. Each contribution averages over all 480 requests, assigning zero to requests outside the group.

At three draws Huffman exceeded Native by $.35$\,pp under R and $.42$\,pp under A. The paired intervals were $[.06,.65]$ and $[.09,.77]$\,pp. Against Flat both differences were only $.08$\,pp and both intervals included zero. Raw had the highest three-draw hit rate in both blocks. These comparisons are exploratory.

Theorem~\ref{thm:order} applies to 76 of 343 nonsingleton heads under R and 48 of 356 under A. Its size test covers only eight of the 79 recoveries under R and two of the 98 under A. The theorem compares model agreement, whereas these recoveries concern labels.

\section{Four-choice evaluation protocol}\label{app:four}

\paragraph{Source groups.}
Sections~\ref{sec:kl-data} and~\ref{sec:gold} use Belebele in English, Simplified Chinese
and Spanish (revision \texttt{7899cdf}) and the 7,600-row AG News test CSV
\citep{bandarkar,zhang2015}. We excluded the development sample that
informed the design. All orders below use ascending SHA-256 of UTF-8 strings.
Development used the first 64 distinct passage links after hashing
\texttt{acl27-shared-hierarchy-round3-belebele-v1}, \texttt{sample},
the link and an empty field joined by line feeds. For development articles,
we hashed \texttt{acl27-shared-semantic-v1:} followed by the zero-based
decimal row index, taking 32 per class without repeated titles. We repaired
decimal character references missing an ampersand, decoded HTML entities,
replaced backslashes with spaces and collapsed whitespace in news text.
Duplicate checks used case folding.

For the new sample we joined the fixed string \texttt{acl27-r4-v1} and
the following fields with line feeds, with no final line feed.
We aligned translations by link and question number and dropped questions
with duplicate trimmed, case-folded choices in any language.
For the first 256 eligible passages ordered by (\texttt{passage}, link)
we took one question each, minimizing the hash of
(\texttt{question}, link, decimal question number). For news we used
(\texttt{news}, decimal row index), taking 128 articles per topic and
excluding titles or descriptions seen previously, including in development.
We alternated fitting and evaluation in that order, restarting within each topic.

Topics were World, Sports, Business, Science and technology, in that order.
In rotation $r$, slot $j$ held option $(j-r)\bmod 4$ for $j,r\in\{0,1,2,3\}$.
Each rotation started from an empty context. Each split per model has
$128\times3\times4=1{,}536$ reading and $256\times4=1{,}024$ news prompts.

\par\medskip\noindent\begin{minipage}{\linewidth}
\paragraph{Prompts.}
We used plain text without a chat template, with single line feeds and
no trailing whitespace.
\begingroup\small\setlength{\topsep}{6pt}\setlength{\partopsep}{0pt}
\begin{verbatim}
Choose the one correct option. Respond with its letter (A, B, C, or D).
Passage: {passage}
Question: {question}
A. {a}
B. {b}
C. {c}
D. {d}
Answer:
\end{verbatim}
\endgroup

For news, the passage and question lines became
\begingroup\small\setlength{\topsep}{6pt}\setlength{\partopsep}{0pt}
\begin{verbatim}
Headline: {title}
News: {description}
Question: Which topic best describes this news article?
\end{verbatim}
\endgroup
\end{minipage}\par
\paragraph{Scores.}
We used Qwen2.5-1.5B-Instruct and LFM2.5-1.2B-Instruct \citep{qwen,lfm25}
in Q8\_0 with \texttt{llama.cpp} build \texttt{b11669} and a 2,048-token
context. A space and a letter appended exactly one token. IDs for A--D were
$(362,425,356,422)$ and $(835,879,841,889)$. We converted the final
float32 logits to float64, subtracted their maximum, applied softmax over
the vocabulary and conditioned on these IDs. Their minimum combined mass
on the CPU holdout was $82.97\%$ after rounding. A common power-of-two
denominator for binary64 weights lets us compare ten times the cumulative
child mass with nine times the parent mass in integer arithmetic.

\paragraph{Fitting and ties.}
For each task and model, Fit chooses a single tree before evaluating the held-out prompts. It maximizes fitting gold coverage over all 26 trees. Leaves 1--4 refer to
printed letters on Belebele and to topics after undoing the rotation on AG News.
The unique CPU winners for reading and news were $(((1,3),2),4)$ and
$(((1,2),4),3)$ for Qwen, and $(((1,2),3),4)$ and $((1,3),(2,4))$ for LFM.
For ties in fitting we take the first tree in recursive partition order.
Take the smallest remaining index, enumerate its block in descending
bitmask order (index $i$ contributes $2^{i-1}$), then partition the rest.
Skip one-block splits and combine subtree choices lexicographically.
Equal child masses favor the smallest descendant index.

For the Huffman queue, ties also favor the smallest descendant index. We compared the rank and Huffman draw probabilities on each held-out input by cross multiplication of integer ratios.

\paragraph{Choosing the primary scores.}
Using the first 32 development prompts by hash in each model and task, we checked CPU against CUDA before selecting the backend. We required identical gold access for each of the 26 trees and the rank chain, and mean absolute change in conditional gold probability below $.005$ per panel. Three of the 128 records changed gold access and both LFM panels exceeded the probability tolerance. We therefore use the CPU scores throughout, with the same prompts on a Tesla T4 as a sensitivity check. The primary shards came from an Intel Core i5-12500H and a second CPU host with unrecorded processor model. We recomputed the statistics on these saved scores.

\subsection{Paired differences and the original comparison}\label{app:results}
For Tables~\ref{tab:four} and~\ref{tab:paired} we average within source groups, giving each task half the weight. The groups are passages for Belebele and articles for AG News. Group sizes are constant within each task. For each of 10,000 paired replicates we resample passages and, independently, articles within topic, keeping all translations and rotations together. With groups sorted by their recorded identifiers within strata, we use NumPy PCG64 multinomial counts with seeds 20261128 and 20261228 for reading and news. Fit stays fixed. All intervals in the paper use the 2.5th and 97.5th percentiles and condition on the scores. They do not account for model choice or multiple comparisons.

\begin{table}[htb]
\centering
\caption{Four-choice differences in pp, Huffman minus the named control. Coverage uses support membership. Hits use the probability of at least one correct answer. Brackets give paired 95\% intervals.}
\label{tab:paired}
\small
\begin{tabular*}{\linewidth}{@{\extracolsep{\fill}}llrrr@{}}
\toprule
Model & Control & Coverage & One draw & Three draws\\
\midrule
Qwen & Fit & $+.879$ & $-.295$ & $+.051$\\
 & & $[+.488,+1.367]$ & $[-.392,-.208]$ & $[-.004,+.115]$\\
 & Flat & $+1.318$ & $-.248$ & $+.049$\\
 & & $[+.732,+1.986]$ & $[-.326,-.178]$ & $[-.015,+.123]$\\
\addlinespace
LFM & Fit & $+2.295$ & $-.734$ & $+.114$\\
 & & $[+1.660,+2.995]$ & $[-.866,-.610]$ & $[+.021,+.215]$\\
 & Flat & $+6.364$ & $-.837$ & $+.284$\\
 & & $[+5.192,+7.601]$ & $[-.964,-.718]$ & $[+.127,+.447]$\\
\bottomrule
\end{tabular*}
\end{table}

The original test required a coverage gain of at least one pp over Fit and a strictly positive lower interval endpoint for each model. The rank chain, which coincided with Huffman on these inputs, missed this criterion for Qwen. Against Fit it recovered no Qwen gold answer on AG News. The Flat comparisons, KL analysis and repeated draws were exploratory. On GPU scores the rank and Huffman laws again coincided. The coverage gains over a separately fitted tree were $.993$\,pp for Qwen and $2.409$\,pp for LFM, again below the joint criterion.

\paragraph{The draw budget in Figure~\ref{fig:draws}.}
For label $y$, let $b_m(q)=1-(1-q)^m$ and $\delta=b_m(H_y)-b_m(F_{\mathrm{flat},y})$. Average $\delta$ separately on recovered and shared labels, assigning zero outside each group and retaining the original denominators. These terms sum to the total since Flat keeps only head leaves. The shared term tends to zero as $m$ grows. For three draws the Huffman gaps against Raw were $-.351$\,pp for Qwen and $-.295$\,pp for LFM. With a single greedy choice, gold accuracy was $83.14\%$ and $66.23\%$, respectively.

\section{Large menus and numerical verification}\label{app:scale}

\subsection{Intent names and next tokens}\label{app:large}
Table~\ref{tab:scale} compares three trees in Section~\ref{sec:scale}. The units of evaluation differ. An intent has one labeled answer. A sentence prefix has a panel of human responses, with repetitions counted. We fix the probabilities before changing trees in both cases.

\begin{table}[htb]
\centering
\caption{Means at $p=.90$. Count is the number of surviving answers. KL is in nats. Coverage and one-draw hit rate use labeled intents or first tokens of human completions, in percent. Each request or sentence prefix has equal weight within its panel.}
\label{tab:scale}
\small
\begin{tabular*}{\linewidth}{@{\extracolsep{\fill}}llrrrr@{}}
\toprule
Panel & Tree & Count & KL & Coverage & One draw\\
\midrule
60 intents, 1.5B & Flat &1.81&.033220&72.22&57.78\\
 & Rank &15.30&.014899&83.78&57.44\\
 & Huffman &15.38&.014831&83.89&57.44\\
\addlinespace
60 intents, 3B & Flat &1.29&.014049&76.33&68.42\\
 & Rank &5.07&.008598&79.33&68.34\\
 & Huffman &5.07&.008598&79.33&68.34\\
\addlinespace
Next token, 1.5B & Flat &154.80&.100449&83.68&16.46\\
 & Rank &19.99&13.287000&43.02&14.42\\
 & Huffman &148,078.24&.000885&99.52&15.13\\
\bottomrule
\end{tabular*}
\end{table}

\paragraph{Intent names.}
For the first four domains in the CLINC150 mapping at revision \texttt{828f809}, we took the first 15 test requests per intent in the hash order of Appendix~\ref{app:route}. The resulting 900 requests include the routing pilot and exclude all 480 new requests. For each request we sorted the 60 intent names by hashing its hexadecimal key, a vertical bar and the name, then joined the names with a comma and a space. The prompt below ends at the last colon. A space joins the first two printed lines.

\par\smallskip\noindent\begin{minipage}{\linewidth}
\small
\begin{verbatim}
Classify the request. Reply with exactly one intent name from the list,
including underscores, followed by a newline.
Intents: {labels}
Request: {request}
Intent:
\end{verbatim}
\end{minipage}\par\smallskip

Each completion consists of a space, one intent name and a newline. The 60 token sequences are prefix-free. We summed full-vocabulary log probabilities over each sequence and normalized across complete sequences without length correction. This conditions on one of the 60 canonical completions. It differs from the per-token mask in Section~\ref{sec:route}.

Both Qwen2.5-Instruct checkpoints used the same prompts without a chat template or extra special tokens. A batch of eight requests on Tesla T4 GPUs used a shared prefix computation over the 109 proper prefixes per request. We used Transformers 5.20.2 and PyTorch 2.11.0 with half precision, single-precision projection and log-softmax, and double-precision log sums. In eight single-path checks per model the largest TV distances from packed scores were $.0361$ and $.0021$ for 1.5B and 3B. We also used saved single-precision runs with batch size four. The one-draw differences between Huffman and Flat changed from $-.336$ to $-.342$\,pp for 1.5B and from $-.078$ to $-.080$\,pp for 3B.

In the half-precision runs, 525 and 707 requests respectively had $k=1$. Rank failed to keep the whole head on 25 requests for 1.5B and two for 3B. Stratifying 10,000 resamples by intent (seed 20261216) gave 95\% intervals for the Huffman coverage gain over Flat of $[9.89,13.44]$ and $[2.00,4.11]$\,pp. The corresponding one-draw intervals were $[-.431,-.246]$ and $[-.134,-.021]$\,pp.

\paragraph{First tokens of human completions.}
We used English sentence prefixes from \citet{peelle}, following the released exclusions and corrections. Excluding one example examined during design left 3,084 prefixes with at least 20 responses each. After case folding and collapsing whitespace, we took the 512 smallest SHA-256 digests with the tag \texttt{peelle-top-p-v1|} prepended. Appending a space and the cleaned completion extended the prefix encoding in all 53,299 response records. We kept only the first additional ID. Matching it need not complete a word.

Qwen2.5-1.5B-Instruct in Q8\_0 scored each plain prefix on CPU with \texttt{llama.cpp} build \texttt{b11669}. We recomputed a temperature-one softmax in double precision from cached logits on all 151,936 output IDs. We included IDs with empty pieces. For a prefix with response frequencies $r_i$ summing to one, coverage is $\sum_{i\in A_T}r_i$ and hit rate is $\sum_i r_iF_{T,i}$. Resampling prefixes with their response panels fixed (10,000 draws, seed 20261127) gives a Huffman gain over Flat of $15.85$\,pp in coverage $[14.19,17.61]$ and a one-draw change of $-1.33$\,pp $[-1.47,-1.19]$. These intervals condition on the observed respondents.

Only 13 prefixes had small heads. Eleven had a single reachable ID and two had a pair. Of the remaining 499, all but one ID were reachable on 19 prefixes and all IDs were reachable on 480. Rank left less than $10^{-6}$ of the original mass on 52 prefixes. Its median KL was $12.86$ nats. Even among prefixes where it kept the most probable ID, 246 had KL at least 10 nats. Hence loss of the top token alone cannot explain the large divergence.

\subsection{Arithmetic and exhaustive checks}\label{app:numeric}
For Tables~\ref{tab:ratios} and~\ref{tab:scale}, we represented the positive binary64 weights as integers on a common power-of-two denominator and used the total of these integers for normalization. We compared child sums by integer cross multiplication. Ties in sorting use the smallest original label index. The vocabulary Huffman implementation uses two sorted queues, one for leaves and one for merged blocks. It takes leaves first at equal mass and then uses ID or creation order within the respective queue. On the smaller menus a tied merge favors the least descendant index.

\paragraph{Computing KL.}
On four and 60 answers we propagate the rational ratio $F_{T,i}/w_i$ in~\eqref{eq:path} and evaluate its logarithm in double precision using \texttt{log1p} on the relative gain. We omit discarded coordinates. For vocabulary Rank we propagate the probability of visiting the remaining block and sum the surviving leaves' KL contributions directly. The saved and recomputed support sizes agree, and mass and hit summaries agree within $2\times10^{-11}$ per prefix. For the 55 reversals in Section~\ref{sec:scale}, we recomputed the agreement on the remaining head and checked~\eqref{eq:reversal} to absolute error below $10^{-12}$.

\paragraph{Enumerating trees.}
At each node we partition the labels into at least two unordered blocks and choose a subtree on each block recursively. Every tree occurs once since its root partition and subtrees determine it. For four labels the root can have a singleton and a triple ($4\cdot4$ trees), two pairs (three), one pair and two singletons (six), or four singletons (one). We minimized KL over these 26 trees separately for each presentation. No such enumeration was attempted on larger menus. On the GPU scores at $.90$, 542 pairs satisfied $1<k<4$ and the largest Huffman ratio was $1.0508$.

\paragraph{Certifying the contraction comparison.}
For Table~\ref{tab:contraction} we checked all 133,120 tree evaluations at $p=9/10$ on the same CPU scores. We used printed order for Belebele and restored topic order for news. We found one input with a visited tie and no cutoff equalities. We checked independent enumerations with 50- and 60-digit calculations. To decide exact optimality we first merged identical rational output laws.

For every distinct candidate on the 539 interior inputs we enclosed each log ratio using $x=F_{T,i}/w_i\ge1$ on survivors and $t=(x-1)/(x+1)$. Integrating the geometric series for $2/(1-t^2)$ gives
\[
 0\le\log x-2\sum_{h=0}^{13}\frac{t^{2h+1}}{2h+1}
 \le\frac{2t^{29}}{29(1-t^2)} .
\]
The upper bound replaces every remaining denominator by 29. After weighting by the output probabilities, the smallest upper bound was strictly below every other law's lower bound on each input. We counted optimal trees by equality to that rational minimizing law. Rational intervals also certify the displayed rounding of the gaps and ratios. These checks condition on stored weights and do not bound inference error.

\paragraph{Finite checks of the proofs.}
We checked the support, agreement and equality statements with exact rational arithmetic. We took every nonincreasing integer vector in $\{1,\ldots,8\}^d$ for $2\le d\le4$ and in $\{1,\ldots,6\}^5$ for $d=5$, normalized by its sum. The thresholds were $.667,11/16,.70,.75,.76,.80,.90,.95$. For each input we tested the utilities $(x-t)_+=\max(x-t,0)$ at $t=0$ and every distinct leaf weight. On a finite grid every nondecreasing convex utility agrees with a piecewise linear interpolant whose initial slope and successive slope increments are nonnegative, so a constant and these hinges suffice. All applicable checks passed across 548,544 tree comparisons. Of these, 229,558 met the size condition. Outside it we found 24,278 strict reversals of the agreement inequality. These finite checks supplement the proofs.

For the contraction in Theorem~\ref{thm:contract}, we used every sorted integer vector of length two through six over 1 through 7, normalized by its sum, at $.667,.70,.75,.80,.90,.95$. Enumerating all Huffman merge ties on these 10,248 inputs gave 79,014 histories. Of 7,921 contractions, 3,857 strictly increased agreement and the rest left it unchanged. Equation~\eqref{eq:bridge} gave the exact change in every case. These counts include multiple histories for the same weights. They do not estimate the frequency of improvement on model scores.

\paragraph{Strict comparisons in Algorithm~\ref{alg:scan}.}
For $p=u/v$ and integer weights with any common scale, the sign of $z-D$ is the sign of $u(S_{i+1}-D)-(v-u)w_i$. We compared both running minima against direct suffix sums on all nonincreasing vectors over 1 through 10 of lengths two through eight at $.667,.70,.75,.80,.90,.999$. All 262,482 comparisons agreed. Of 30,906 interior cases, ten passed the one-cut test but failed the binary test. Two of these ten had equality at rank one after removing the tail.

\end{document}